\ifdefined\pdfminorversion\pdfminorversion=7\relax\fi
\documentclass{article}
\usepackage{iclr2027_conference,times}
\iclrfinalcopy
\usepackage{xcolor}
\definecolor{blue}{rgb}{0,0,0}
\usepackage{hyperref}
\hypersetup{hidelinks,hypertexnames=false,bookmarksnumbered=true,
  pdftitle={Reusing Trainable States, Not Just Solutions: Policy-Archive Search at Test Time for Automated Discovery},
  pdfauthor={Haijian Lu, Yuanhao Zeng, Kai Wu, Wei Wang, Jing Liu}}
\usepackage{url}
\fancypagestyle{accepted}{%
  \fancyhf{}%
  \fancyhead[L]{\small Accepted at ICLR 2027}%
  \fancyfoot[C]{\thepage}%
  \renewcommand{\headrulewidth}{0.4pt}%
}
\usepackage{graphicx}
\usepackage{float}
\usepackage{placeins}
\usepackage{needspace}
\usepackage{booktabs}
\usepackage{multirow}
\usepackage{amsmath,amssymb}
\usepackage{algorithm}
\usepackage{algorithmic}

\title{\raggedright Reusing Trainable States, Not Just Solutions:\\Policy-Archive Search at Test Time for Automated Discovery}
\author{\normalfont
\makebox[\dimexpr\textwidth-2\tabcolsep\relax][c]{%
\begin{tabular}{c}
\bfseries Haijian Lu$^{1,2}$ \quad Yuanhao Zeng$^{3,2}$ \quad Kai Wu$^{1}$\thanks{Corresponding authors: Kai Wu and Wei Wang.} \quad Wei Wang$^{4,2}$\footnotemark[1] \quad Jing Liu$^{1}$ \\[0.45em]
\small $^{1}$Xidian University \quad $^{2}$Beijing Institute for General Artificial Intelligence \\
\small $^{3}$ShanghaiTech University \quad $^{4}$University of Science and Technology Beijing
\end{tabular}}%
}

\begin{document}
\maketitle
\pagestyle{plain}
\thispagestyle{accepted}

\begin{abstract}
Test-time discovery can accumulate two coupled histories: the solutions found during search and the trainable policies produced by successive test-time updates. Test-time search with frozen language models reuses discovered solutions, while test-time training additionally updates the model using verifier feedback on newly generated candidates. Yet such methods typically continue training from the most recently updated policy; earlier policies are never again eligible for an update. Solution reuse preserves sampled outcomes, but not the earlier proposal distributions that produced them. Moreover, a policy's proposal behavior depends on the evolving context provided by previously discovered solutions---the Solution Archive. A later Solution Archive can therefore elicit different behavior from a frozen historical policy. Empirically, re-evaluating policies saved at different training stages under the same later Solution Archive reorders their relative performance---earlier states can even outperform the latest one. The starting point of each update is therefore a search decision, not a fixed sequence. We introduce PAST (Policy-Archive Search at Test Time), which extends reuse from solutions to trainable policies. Its Policy Archive allows learning to resume from a historical state under the current Solution Archive, creating a new continuation branch. We instantiate PAST with ProgressEMA, which uses observed capability and delayed parent-to-child progress to choose which archived policy receives the next update. Across three verifier-driven mathematical discovery tasks, PAST--ProgressEMA reaches better frontiers than the Current-only method, which always continues from the latest policy, while maintaining high per-epoch proposal quality even when the cumulative frontier plateaus. These results show that reusing trainable policies, not just solutions, can improve test-time discovery.
\end{abstract}

\centerline{%
  \href{https://cnfjlhj.github.io/PAST/}{%
    \raisebox{-0.15em}{\includegraphics[height=0.94em]{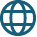}}%
    \hspace{0.38em}\textcolor[HTML]{185D7A}{\textbf{Project}}}%
  \hspace{2em}%
  \href{https://github.com/cnfjlhj/PAST}{%
    \raisebox{-0.15em}{\includegraphics[height=0.94em]{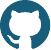}}%
    \hspace{0.38em}\textcolor[HTML]{185D7A}{\textbf{Code}}}%
}

\section{Introduction}

How should test-time discovery reuse both the solutions it finds and the trainable policies produced along the way? Frozen-policy search methods such as FunSearch~\citep{romera2024funsearch} and AlphaEvolve~\citep{novikov2025alphaevolve} reuse discovered solutions as contexts for generating new candidates. Test-time training methods such as ThetaEvolve~\citep{wang2025thetaevolve} and TTT-Discover~\citep{yuksekgonul2026tttdiscover} additionally adapt the proposal policy using verifier feedback on newly generated candidates.

A Solution Archive preserves sampled outcomes and keeps them available as future generation contexts, while successive trainable states record how the proposal policy changes through updates. Current approaches typically preserve the first history for reuse while restricting future updates to policies from the latest training stage. In the \textbf{Current-only} case, writing $p_t$ for the policy at round $t$, learning proceeds along $p_0\rightarrow\cdots\rightarrow p_t$, and only $p_t$ remains eligible for the next update. We call this serial update path \textbf{single-chain continuation}.
TTT-Discover follows this pattern; throughout the experiments, \textbf{Current-only} denotes our local implementation of this baseline.

\begin{figure}[htbp]
  \centering
  \includegraphics[width=0.82\linewidth]{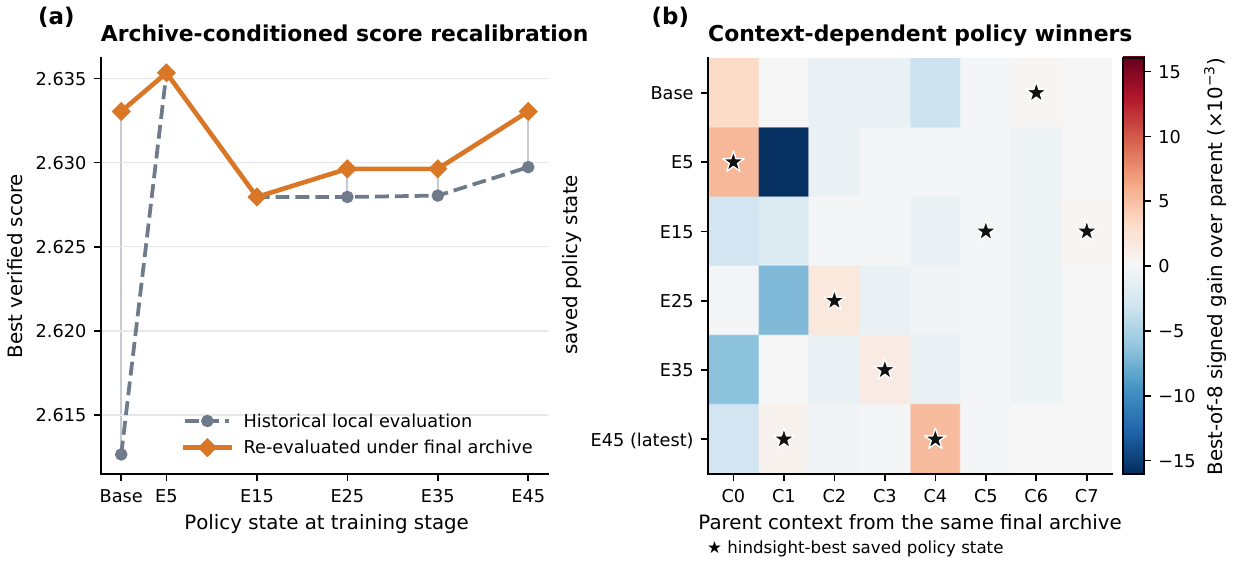}
  \caption{\textbf{Historical policies can expose different opportunities under a common later Solution Archive on 26-circle packing (CP26) with Qwen3-8B.}
  \textbf{(a)} Re-evaluating six saved policies without further updates under the same final Solution Archive changes their ranking relative to their original evaluations (Spearman $\rho=0.493$). \textbf{(b)} Rows denote six frozen policy states, and columns C0--C7 denote eight fixed solution parents from the final Solution Archive. Each cell shows the best signed gain over the parent among eight proposals, with positive values indicating improvement. A star marks one highest-scoring policy per column. At C5, E15 and E25 tie, and neither improves on the parent. E45 is the latest policy tested.}
  \label{fig:motivation}
\end{figure}

An earlier policy can still be useful after the Solution Archive has grown. We can evaluate it with solutions from the later archive without updating its weights. In our Circle Packing 26 (CP26) probe (\textcolor{blue}{Appendix~\ref{sec:cp26-frozen-probe}}), six policies rank differently under the common final archive than in their original evaluations; for some solution parents, an earlier policy outperforms the latest one (Figure~\ref{fig:motivation}).

We therefore ask: \emph{why should the next update be restricted to the latest policy?} We introduce \textbf{PAST (Policy-Archive Search at Test Time)}, which lets the search choose which saved policy to continue training from. Alongside the Solution Archive, PAST maintains a Policy Archive of LoRA adapters and their matching optimizer states. Each update starts from an eligible state selected from this archive. When PAST selects a historical state, it restores that state under the current Solution Archive, collects fresh on-policy rollouts, updates the restored state, and appends the resulting child as a new continuation branch.

Our contributions are:
\begin{enumerate}
  \item We identify a missing form of reuse in current test-time discovery: methods reuse past solutions but typically do not reuse earlier policies for future updates. We show that these earlier states can still generate useful, complementary proposals when paired with later discovered solutions.

  \item We introduce PAST, which organizes saved trainable states in a Policy Archive and turns the choice of continuation state into an explicit search decision. By storing recoverable adapter--optimizer states, PAST can branch future training from selected current or historical policies under the current Solution Archive.

  \item We compare three continuation strategies within PAST. In the primary 50-update runs, ProgressEMA outperforms ScorePUCT and Uniform on AC1 and Erd\H{o}s and ties for first with ScorePUCT on CP26.
\end{enumerate}

\Needspace{10\baselineskip}
\section{Related Work}

\paragraph{Automated discovery with solution archives.}
FunSearch, ReEvo, AlphaEvolve, and OpenEvolve combine language-model generation, executable verification, and program archives in iterative search loops~\citep{romera2024funsearch,ye2024reevo,novikov2025alphaevolve,openevolve2025}. Subsequent systems improve sample efficiency through diversity-aware parent selection and candidate generation~\citep{lange2025shinkaevolve,yang2026turboevolve}. These methods update the program archive while keeping the proposal model fixed.

\paragraph{Test-time policy learning.}
ThetaEvolve integrates test-time reinforcement learning into open-problem search, allowing the proposal policy to learn from experience on the problem~\citep{wang2025thetaevolve}. TTT-Discover argues that this learning should target frontier improvement rather than average reward---within a finite budget, one breakthrough matters more than improving every rollout---and combines a high-reward-tail entropic objective with PUCT solution reuse~\citep{yuksekgonul2026tttdiscover}. Policy of Thoughts recasts reasoning as within-instance online optimization, combining MCTS for structured exploration with GRPO updates to a transient per-instance LoRA adapter~\citep{jiao2026pot}. Most of these methods continue training from the latest policy. PAST chooses the starting point for each update from policies saved at different training stages.

\paragraph{Diversity and uncertainty in policy training.}
Vector Policy Optimization trains a single policy to emit candidate sets that specialize across scalarizations of vector-valued rewards~\citep{bahlousboldi2026vpo}. UG-TTT maintains an ensemble of LoRA adapters at the same training stage, estimates epistemic uncertainty from adapter disagreement, and uses it as an exploration bonus~\citep{riaz2026ugttt}. PAST can resume training from earlier stages.

\section{Method}
\label{sec:method}

\subsection{Overall Framework}
\label{sec:method-overview}
Standard test-time training for automated discovery follows a single continuation chain $p_0 \rightarrow p_1 \rightarrow \dots \rightarrow p_t$, restricting every update to the most recent policy. PAST retains TTT-Discover's solution-side PUCT reuse mechanism and adaptive entropic training objective~\citep{yuksekgonul2026tttdiscover}. Unlike standard approaches, PAST introduces a search procedure to select the starting state for each test-time policy update. Specifically, PAST maintains two coupled archives throughout discovery: a \textbf{Solution Archive} containing verified candidates and a \textbf{Policy Archive} containing recoverable trainable states. The two archives coevolve: the Solution Archive supplies the current generation context for every policy, while policy continuation produces new proposals that further expand the Solution Archive.

\begin{figure*}[t]
  \centering
  \includegraphics[width=0.93\textwidth]{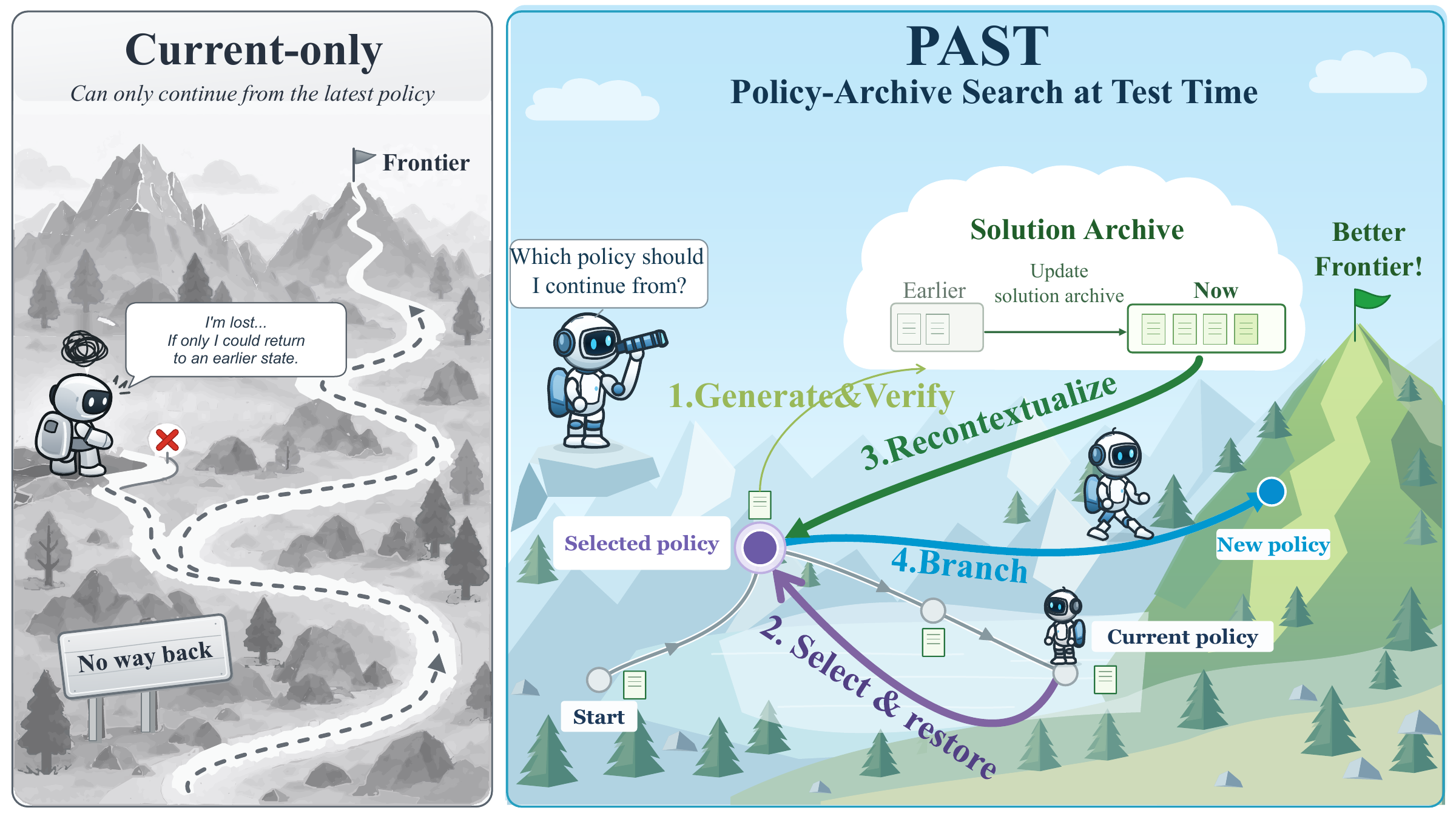}
  \caption{\textbf{Coupled solution--policy search at test time.} Each round begins with direct exploration under the current Solution Archive. PAST then selects a current or historical policy. When a historical policy is selected, PAST restores its trainable state and collects fresh on-policy rollouts under the updated Solution Archive; otherwise, it reuses the direct batch. The selected policy is then updated to create a new continuation branch. Current-only always starts each update from the latest policy state, whereas PAST can revisit earlier states while retaining the latest discovered solutions.}
  \label{fig:method}
\end{figure*}

Figure~\ref{fig:method} illustrates the overall framework: coupled solution--policy search. In this framework, each continuation round, which starts from the active policy (initialized from the base model) and executes four steps, is summarized in Algorithm~\ref{alg:past}:

\paragraph{Step 1: Generate \& Verify.} The active policy generates a direct batch of candidate solutions under the current Solution Archive. Valid candidates are merged into the Solution Archive, updating the generation context for the continuation decision.
    
\paragraph{Step 2: Select.} A continuation selector chooses a parent policy from the evaluated states in the Policy Archive—either continuing from the current active policy or branching from an earlier historical policy.
    
\paragraph{Step 3: Recontextualize.} If the current active policy is selected, its direct batch has already been generated by that policy and can be reused for training. If a historical policy is selected, PAST restores its trainable state and collects a fresh on-policy batch under the updated Solution Archive. Candidates that pass verification are also added to the Solution Archive.

\paragraph{Step 4: Branch.} PAST updates the selected parent policy using its on-policy training batch to produce a child policy, which is appended to the Policy Archive as a new branch while preserving the parent for future continuation.

\begin{algorithm}[H]
\caption{PAST: one continuation round}
\label{alg:past}
\begin{algorithmic}[1]
\REQUIRE Solution Archive $\mathcal{A}$; Policy Archive $\mathcal{P}$; current policy $v_{\mathrm{cur}}$; selector $\mathcal{S}$
\STATE \textbf{Generate \& Verify:} Generate and verify a direct batch $D_{\mathrm{dir}}$ from $v_{\mathrm{cur}}$ under $\mathcal{A}$.
\STATE Merge valid candidates in $D_{\mathrm{dir}}$ into $\mathcal{A}$; record $v_{\mathrm{cur}}$'s batch statistics and update its parent's delayed progress estimate if a parent exists (Section~\ref{sec:allocation}).
\STATE \textbf{Select:} Choose a parent policy $\hat{v} \leftarrow \mathcal{S}(\mathcal{P})$ among evaluated states in $\mathcal{P}$.
\STATE \textbf{Recontextualize:} Set $D_{\mathrm{train}} \leftarrow D_{\mathrm{dir}}$.
\IF{$\hat{v} \neq v_{\mathrm{cur}}$}
  \STATE Restore $z(\hat{v})$ and generate and verify a fresh on-policy batch $D_{\mathrm{fresh}}$ under the updated $\mathcal{A}$.
  \STATE Merge valid candidates in $D_{\mathrm{fresh}}$ into $\mathcal{A}$, record this batch for $\hat{v}$, and set $D_{\mathrm{train}} \leftarrow D_{\mathrm{fresh}}$.
\ENDIF
\STATE \textbf{Branch:} Update $z(\hat{v})$ using $D_{\mathrm{train}}$ to obtain child state $z(w)$.
\STATE Append $w$ as a child of $\hat{v}$ in $\mathcal{P}$, retaining $\hat{v}$ unchanged.
\RETURN Updated $\mathcal{A}$, $\mathcal{P}$, and $w$ as the next round's current policy.
\end{algorithmic}
\end{algorithm}

Thus, unlike traditional tree search methods that maintain separate solution contexts for different branches, PAST shares a single evolving Solution Archive across all policies. Historical policies can be revisited under this shared archive, allowing earlier proposal behaviors to resume in newly discovered contexts. Section~\ref{sec:archive} formalizes the coupled archive representations and state definitions, and Section~\ref{sec:allocation} details \textbf{ProgressEMA} for continuation allocation.
\subsection{ Coupled Solution--Policy Search}
\label{sec:archive}

The overall procedure above relies on two distinct archives with a shared search context. The \textbf{Solution Archive} $\mathcal{A}$ stores the retained valid candidates and supplies the parent contexts sampled by the solution-side PUCT search. 
\textcolor{blue}{For each valid candidate rollout $x$ with raw verifier score $R(x)$, we define an adjusted score $u(x) = \sigma R(x)$, where $\sigma \in \{+1, -1\}$ is chosen for each task so that higher values of $u(x)$ always indicate better performance (Appendix~\ref{sec:implementation}).}
The archive $\mathcal{A}$ is shared across all policy branches and is updated whenever a direct or fresh batch yields valid discoveries.

The \textbf{Policy Archive} $\mathcal{P}$ stores policy states in a rooted tree, keeping earlier policies available for further training even after newer ones are created. Each node $v$ in $\mathcal{P}$ stores a recoverable continuation state
\begin{equation}
    z(v) = (\theta(v), \tau(v)),
    \label{eq:policy-state}
\end{equation}
where $\theta(v)$ is the trainable LoRA adapter and $\tau(v)$ is its matched optimizer state (e.g., AdamW first- and second-moment estimates). Restoring $z(v)$ preserves optimization continuity when resuming from an earlier training stage.

The two archives are coupled through recontextualization. When a historical policy ${v}$ is selected, PAST restores $z({v})$ but retains the latest Solution Archive $\mathcal{A}$ rather than reverting to an earlier solution state. The restored policy therefore generates candidates conditioned on the current discovery context, and the resulting fresh batch can further expand $\mathcal{A}$ before being used for the on-policy continuation update.

At each round, $v_{\mathrm{cur}}$ is the active trajectory policy whose direct batch provides the mandatory evaluation for that round. A newly created child is initially pending and becomes eligible for selection only after completing its direct evaluation batch at the start of the next round, ensuring that every selectable policy state has an empirical observation under the evolving Solution Archive. 

\subsection{Continuation Allocation}
\label{sec:allocation}
Once the Policy Archive contains multiple evaluated policy states, the selector $\mathcal{S}$ determines which state receives the next update. Ideally, a continuation point should maximize the expected cumulative improvement over a remaining horizon of $b$ updates:
\begin{equation}
    V_b^{\pi}(z(v) \mid \mathcal{H}) = \mathbb{E}\!\left[f(\mathcal{A}_{t+b}) - f(\mathcal{A}_t) \,\middle|\, \hat{v}_t = v, \mathcal{H}, \pi\right],
    \label{eq:continuation-value}
\end{equation}
where $f(\mathcal{A}) = \max_{x \in \mathcal{A}} u(x)$ denotes the best verified score in $\mathcal{A}$ and $\mathcal{H}$ denotes the search history at selection time. Because this multi-step lookahead is unavailable online, \textbf{ProgressEMA} uses two observable signals: the immediate proposal capability of a policy and the delayed progress observed after continuing from it.

Let $\mathcal{V}$ denote the set of evaluated policy states in the Policy Archive.
\paragraph{Observed capability.}
For each evaluated policy state $v \in \mathcal{V}$, its capability score $s(v)$ is the maximum batch-best oriented reward observed across all complete on-policy batches generated by $v$, including fresh batches collected after historical selections.

\paragraph{Delayed continuation progress.}
For the $k$-th continuation of policy $v$, let $q_k^{-}(v)$ be the maximum reward $r(x)$ in the on-policy batch used to train its child. Let $q_k^{+}(v)$ be the maximum reward in that child's direct batch in the next round. We record the difference once the child's evaluation is complete:
\begin{equation}
    \delta^k(v) = q_k^{+}(v) - q_k^{-}(v).
    \label{eq:progress-observation}
\end{equation}
We maintain an exponential moving average of these
observations:
\begin{equation}
\begin{aligned}
    m_1(v) &= \delta^1(v),\\
    m_k(v) &= (1-\eta)m_{k-1}(v)
    + \eta\delta^k(v), \quad k \ge 2.
\end{aligned}
    \label{eq:progress-ema}
\end{equation}
where $\eta \in (0,1]$ controls the weight assigned to the newest observation, and $m(v)$ denotes the latest EMA value for policy $v$.

\paragraph{Selection rule.}
Let $\mathcal{V}^{\mathrm{prog}} \subseteq \mathcal{V}$ contain evaluated policy states with at least one completed delayed-progress observation. ProgressEMA selects
\begin{equation}
\hat{v} =
\begin{cases}
\displaystyle \arg\max_{v \in \mathcal{V}} s(v),
& \text{with probability } \rho,\\[6pt]
\displaystyle \arg\max_{v \in \mathcal{V}^{\mathrm{prog}}} m(v),
& \text{with probability } 1-\rho.
\end{cases}
\label{eq:progress-selector}
\end{equation}
The capability-based rule exploits states with the strongest observed proposals, while the progress-based rule revisits states whose recent continuations yielded the largest improvements in batch-best reward. When no progress-eligible state exists, selection defaults to the capability-based rule; ties are broken first by creation order and then by policy identifier. We use $\rho = 0.7$ and $\eta = 0.95$ across all three tasks (see Appendix~\ref{sec:implementation} for ScorePUCT and Uniform definitions).

\section{Experimental Setup}

\paragraph{Discovery problems.}
We evaluate continuation mechanisms on three problems sharing a program-generation, verifier re-execution, and frontier-update interface: \textbf{CP26} maximizes $\sum_{i=1}^{26} r_i$ over non-overlapping circles in the unit square; \textbf{AC1} minimizes a verifier-recomputed upper bound on the first autocorrelation constant $C_1$ using nonnegative step-function constructions; and \textbf{Erd\H{o}s minimum-overlap} minimizes the $C_5$ overlap bound using variable-resolution $[0,1]$-valued step-function constructions. They span geometric construction, harmonic analysis, and combinatorial number theory. Appendix~\ref{sec:task-definitions} gives the exact domains, objectives, and executable verifier rules.

\paragraph{Common protocol.}
All main experiments use Qwen3-8B, a 32,768-token context, and 50 epochs. Each direct batch generates 8 candidates from each of 8 solution parents, for 64 rollouts; the Solution Archive retains at most 1,000 entries. Current-only and the three PAST variants share the PUCT-style solution-reuse mechanism, training objective, prompt, and adapter--optimizer configuration. Their policy-side allocation strategies determine which state receives each update and whether a fresh batch from a historical policy is required. Appendix~\ref{sec:implementation} lists all method-specific hyperparameters.

\paragraph{Compared methods.}
\textbf{Current-only} is our local Qwen3-8B implementation of TTT-Discover. It preserves TTT-Discover's solution-side PUCT and adaptive entropic objective while continuing each update from the latest policy state, making it the controlled comparison for latest-only versus archive-based continuation. \textbf{UG-TTT}~\citep{riaz2026ugttt} maintains $K=5$ LoRA members at one training stage. It represents a complementary same-stage ensemble approach and shares the task, base model, and solution-search protocol while retaining its native ensemble-specific adaptation configuration. Within PAST, \textbf{PAST--ProgressEMA} allocates updates using observed capability and delayed parent-to-child progress, while \textbf{PAST--ScorePUCT} and \textbf{PAST--Uniform} test alternative allocation strategies within the same continuation framework.

\paragraph{Evaluation.}
The primary outcome is the cumulative best verifier score found during search: higher is better for CP26, and lower is better for AC1 and Erd\H{o}s. We report this frontier under two budget alignments. \textbf{Training epoch} aligns the outer-loop update horizon; \textbf{cumulative actual rollouts} counts generated candidates from direct and historical-fresh batches, including unsuccessful candidates. Each completed epoch of Current-only and UG-TTT normally generates 64 rollouts, while PAST adds 64 when selecting a historical parent. Rollout budgets are defined in Appendix~\ref{sec:matched-rollout-comparison}.

\paragraph{Controls and mechanism diagnostics.}
We evaluate two historical-continuation controls on AC1. \textbf{Frozen-history} generates proposals from archived policies while training only the latest policy on its own on-policy rollouts. \textbf{Latest-only-extra} allocates the extra sampling to the latest policy. Each method retains its own verified discoveries. On AC1 S0, PAST--ProgressEMA and both controls follow the same collection and update schedule, with 28 updates and 3,200 rollouts each. The matched-schedule comparison is reported in Table~\ref{tab:allocation}. On AC1 S0, we also evaluate \textbf{Capability-only} ($\rho=1$), \textbf{Progress-only} ($\rho=0$), Uniform, and ScorePUCT. Capability-only selects the active node with the highest observed on-policy batch-best reward, while Progress-only selects by delayed progress $m(v)$. Appendix~\ref{sec:ac1-continuation-controls} details the controls and selector ablations.

Finally, a fixed-archive diagnostic examines one-step continuation gains at AC1 branch points 13, 20, and 31. We select high- and low-progress parents using pre-experiment EMA values. Each parent undergoes three one-step continuation repeats, restoring its adapter and matching optimizer state, collecting 64 fresh on-policy training rollouts, and performing one update. Parents and children are evaluated under the same eight solution contexts with 128 fresh evaluation rollouts per state (Appendix~\ref{sec:fixed-sa-diagnostic}).

\section{Results and Analysis}\label{sec:results}

In this section, we evaluate PAST at both the outcome and process levels. We first compare discovery outcomes under shared update and rollout budgets, then examine historical continuation and allocation through controlled studies before analyzing search dynamics across the two archives.
\subsection{Discovery Outcomes, Robustness, and Compute Efficiency}

\begin{figure}[!htbp]
\centering
\includegraphics[width=0.96\textwidth]{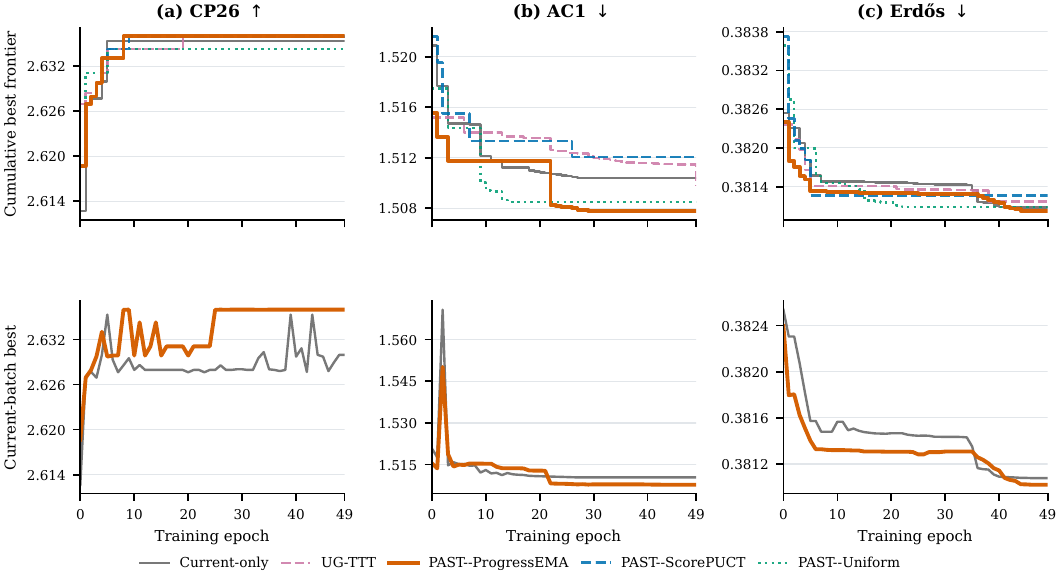}
\caption{Primary 50-update discovery trajectories. Top: cumulative best over each run's recorded batches for Current-only, UG-TTT, and the three PAST selectors. Bottom: best verifier score in the current epoch's direct batch for Current-only and PAST--ProgressEMA. Arrows indicate the favorable direction. The lower row distinguishes current proposal quality from a cumulative frontier that can remain flat after an early discovery.}
\label{fig:cross-task-frontier-and-batch}
\end{figure}

Figure~\ref{fig:cross-task-frontier-and-batch} follows both the cumulative verified frontier and the best verifier score in each direct batch. The cumulative frontier records what each method has discovered by a given update, while the direct-batch trajectory shows what its current policy proposes as search proceeds.

\Needspace{5\baselineskip}
Discovery unfolds differently across tasks. CP26 plateaus early, whereas AC1 and Erd\H{o}s continue to improve later in the horizon. On CP26, direct-batch quality continues to vary after the cumulative frontier has stabilized, separating the proposals available for the next update from the best solution already retained. Table~\ref{tab:cross-task-main} reports the final frontiers.

\begin{table}[t]
\centering
\caption{Verified discovery outcomes. (a) Primary 50-update runs. (b) Comparison at matched task-level rollout caps. See Appendix~\ref{sec:matched-rollout-comparison} for the CP26 shared-archive continuation protocol and budget accounting. Higher is better for CP26 and lower is better for AC1 and Erd\H{o}s. In (a), bold marks the best value and underlining marks the second-best value within each task. In (b), bold marks strictly better results at the displayed precision.}
\label{tab:cross-task-main}
\setlength{\tabcolsep}{9pt}
\renewcommand{\arraystretch}{1.12}
\normalsize
\begin{tabular*}{0.82\linewidth}{@{\extracolsep{\fill}}lccc@{}}
\toprule
\multicolumn{4}{@{}l}{\textbf{(a) Matched update budget (50 updates)}} \\
\midrule
Method & CP26 $\uparrow$ & AC1 $\downarrow$ & Erd\H{o}s $\downarrow$ \\
\midrule
Current-only & 2.635328 & 1.510404 & \underline{0.381077} \\
UG-TTT & \underline{2.635896} & 1.509747 & 0.381172 \\
\midrule
PAST--Uniform & 2.634292 & \underline{1.508499} & 0.381085 \\
PAST--ScorePUCT & \textbf{2.635983} & 1.512072 & 0.381265 \\
PAST--ProgressEMA & \textbf{2.635983} & \textbf{1.507767} & \textbf{0.381020} \\
\midrule
\multicolumn{4}{@{}l}{\textbf{(b) Matched actual-rollout caps}} \\
\midrule
Rollout budget & 5,888 & 5,440 & 4,544 \\
\midrule
Current-only & 2.635983 & 1.510404 & 0.381076 \\
UG-TTT & 2.635983 & 1.509747 & 0.381048 \\
PAST--ProgressEMA & 2.635983 & \textbf{1.507767} & \textbf{0.381020} \\
\bottomrule
\end{tabular*}
\end{table}

\paragraph{Discovery outcomes.}
At the shared 50-update horizon, PAST--ProgressEMA reaches a better endpoint than Current-only and UG-TTT on all three tasks. Among the PAST variants, ScorePUCT ties ProgressEMA on CP26 but trails Uniform on AC1 and Erd\H{o}s; ProgressEMA is the only continuation strategy that is best or tied-best on every task. At matched rollout caps, PAST--ProgressEMA ties both baselines on CP26 to six decimal places and retains better frontiers on AC1 and Erd\H{o}s (Table~\ref{tab:cross-task-main}(b)).

\paragraph{Robustness across runs.}
On AC1 and Erd\H{o}s, PAST--ProgressEMA outperforms Current-only in six of six seed-paired comparisons at 50 updates and five of six under a 3,200-rollout cap. On CP26, all three descriptive comparisons favor PAST at both budgets (Appendices~\ref{sec:seed-replication} and~\ref{sec:rollout-seeds}).

\paragraph{Sensitivity analysis.}
On AC1, under a common cap of 3,200 actual rollouts, changing the selection mixture ($\rho=0.3$) or EMA weight ($\eta=0.8$) preserves PAST--ProgressEMA's mean advantage over Current-only across three seeds (1.510358 and 1.508962 versus 1.511771; Appendix~\ref{sec:ac1-continuation-controls}).

\paragraph{Computational efficiency.}
At matched caps on AC1 and Erd\H{o}s, PAST--ProgressEMA uses 50 updates versus 85 and 71 for Current-only. Measured training and restoration NPU-hours fall by 35.1\% and 20.7\%, and token counts by 6.4\% and 3.2\%, respectively (Appendix~\ref{sec:implementation}).

\subsection{Isolating Historical Continuation and Allocation Signals}
\label{sec:controlled-continuation}

\paragraph{Historical continuation.}
On AC1 S0, PAST--ProgressEMA, Frozen-history, and Latest-only-extra share the same collection and update schedule: 28 updates and 3,200 candidates each. PAST--ProgressEMA achieves an upper bound of 1.507896, compared with 1.511275 for both controls (Table~\ref{tab:allocation}). This matched experiment supports the benefit of reopening historical training branches beyond historical sampling or extra latest-policy sampling. Appendix~\ref{sec:ac1-continuation-controls} also reports an AC1 S1 comparison favoring Latest-only-extra.

\begin{table}[!t]
\centering\small
\caption{Historical-continuation controls on AC1 S0 with the same collection and update schedule: 28 updates, 3,200 rollouts. Lower is better.}
\label{tab:allocation}
\setlength{\tabcolsep}{6pt}
\begin{tabular}{@{}lr@{}}
\toprule
Method & Best verified upper bound $\downarrow$ \\
\midrule
PAST--ProgressEMA & \textbf{1.507896} \\
Frozen-history & 1.511275 \\
Latest-only-extra & 1.511275 \\
\bottomrule
\end{tabular}
\end{table}

\paragraph{Signal ablations.}
On AC1 S0, under the 3,200-rollout cap, ProgressEMA reaches 1.507896 versus 1.510974 for Capability-only and 1.509323 for Progress-only. The results favor combining the two signals on this seed; comparisons with Uniform and ScorePUCT are in Appendix~\ref{sec:ac1-continuation-controls}.

\Needspace{6\baselineskip}
\paragraph{Fixed-archive continuation.}
Because online delayed progress is observed as the Solution Archive evolves, we further examine whether high- and low-progress parents differ in continuation gains when the archive is fixed. Across AC1 snapshots at branch points 13, 20, and 31, high-progress parents show larger mean one-step gains than low-progress parents. The high-minus-low differences in best-upper-bound gains are 0.003082, 0.001016, and 0.000568, respectively (Table~\ref{tab:fixed-sa-diagnostic}; protocol in Appendix~\ref{sec:fixed-sa-diagnostic}). These results support an association between delayed progress and one-step continuation gains under the tested solution contexts.

\begin{table}[!htbp]
\centering
\small
\setlength{\tabcolsep}{3pt}
\caption{Fixed-archive AC1 continuation diagnostic. Parent and child values are best-of-128 verified upper bounds; lower is better. Child statistics use three continuation repeats. Gain is the parent value minus the child mean; higher is better. Appendix~\ref{sec:fixed-sa-diagnostic} gives the protocol.}
\label{tab:fixed-sa-diagnostic}
\renewcommand{\arraystretch}{1.12}
\begin{tabular*}{\linewidth}{@{\extracolsep{\fill}}llrrcr@{}}
\toprule
Branch & Group & Pre-cont. EMA & No-update $\downarrow$ & Child mean $\pm$ SD $\downarrow$ & Gain $\uparrow$ \\
\midrule
13 & Low & 0 & 1.51533509 & $1.51520627 \pm 0.00001397$ & $+0.000129$ \\
13 & High & 0.000107 & 1.51521634 & $1.51200534 \pm 0.00117142$ & $+0.003211$ \\
\addlinespace[2pt]
20 & Low & $\sim 0$ & 1.51125843 & $1.51125843 \pm 0.00000312$ & $\sim 0$ \\
20 & High & 0.000008 & 1.51125843 & $1.51024251 \pm 0.00004282$ & $+0.001016$ \\
\addlinespace[2pt]
31 & Low & $\sim 0$ & 1.51099238 & $1.51099238 \pm {\sim}0$ & $\sim 0$ \\
31 & High & 0.000086 & 1.51099238 & $1.51042457 \pm 0.00098348$ & $+0.000568$ \\
\bottomrule
\end{tabular*}
\end{table}

\FloatBarrier
\subsection{Search Dynamics Across Archives}
\label{sec:search-dynamics}

\begin{figure}[!htbp]
\centering
\includegraphics[width=\linewidth]{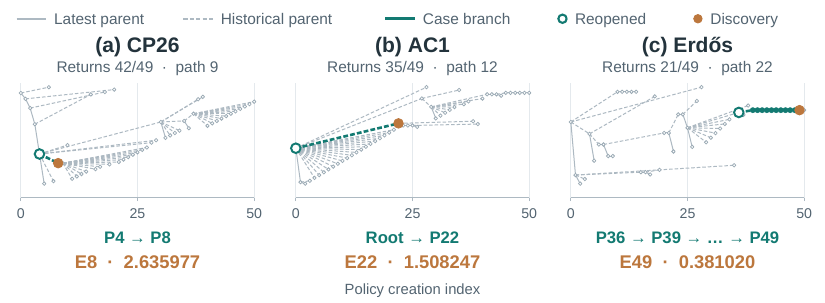}
\caption{\textbf{Scientific discoveries along reopened policy branches.} Parent-link topologies of the three primary PAST--ProgressEMA runs. Solid and dashed edges denote latest and historical parents, respectively. Teal paths highlight the three case branches, open teal circles mark reopened policies, and orange circles mark the highlighted discoveries. Returns count historical selections out of the 49 post-root decisions; path counts policies on the longest root-to-leaf path, including the root. Vertical position only separates branches.}
\label{fig:discovery-topology}
\end{figure}

The two archives record different aspects of the same search. The Solution Archive records which programs survive verification, while the Policy Archive records where learning can resume. Figure~\ref{fig:past-search-evolution} in Appendix~\ref{sec:program-family-evolution} follows these histories through the primary PAST--ProgressEMA trajectories, linking changes in the best stored score to program families and historical-policy selections. Figure~\ref{fig:discovery-topology} highlights discoveries along reopened policy branches.

The three tasks develop along different program paths. CP26 moves from hexagonal or staggered constructions to edge-heavy and then interior-heavy rows before plateauing. AC1 progresses from local search through structured LP starts and targeted mutation to population-based or global search. Erd\H{o}s increasingly combines global exploration with local refinement, integrating multiple initialization and parameterization variants within this broader search organization as the frontier improves. Appendix~\ref{sec:program-family-evolution} defines the families and extraction protocol.

The Policy Archive preserves proposal behaviors that remain useful as the Solution Archive evolves. In the controlled CP26 probe, six checkpoints trade places across eight fixed parents under the same later archive: every checkpoint is best for at least one parent, and an earlier checkpoint can outperform E45, the latest checkpoint tested (Figure~\ref{fig:motivation}). Training improves the rate of producing valid programs, while parent-specific strengths remain distributed across training stages. Earlier and later checkpoints therefore provide complementary proposal options under the later archive (Appendix~\ref{sec:historical-policy-opportunity}).

The primary trajectories show how PAST turns these archived options back into active search. Fresh rollouts from historical policies reveal new frontiers on AC1 and Erd\H{o}s, while children trained from historical parents advance the frontier on all three tasks. Across the primary trajectories, historical resampling accounts for approximately $0\%$, $24.03\%$, and $18.25\%$ of the recorded generated-frontier improvement on CP26, AC1, and Erd\H{o}s, respectively, while direct batches from children of historical policies account for $16.98\%$, $47.98\%$, and $15.68\%$ (one trajectory per task; Appendix~\ref{sec:batch-frontier-origin}).

On CP26, one such child moves the six-circle row from the boundary to the interior, changing the initial five-row layout from $(5,5,5,5,6)$ to $(5,5,5,6,5)$ and raising the best stored score from $2.634292$ to $2.635977$. The same batch raises the best score in ProgressEMA's own batches from $2.633035$ to $2.635977$. On AC1, reopening the root policy after a prolonged plateau leads to a new upper bound of $1.508247$ at E22. On Erd\H{o}s, reopening $P_{36}$ at E38 produces a new learning branch that eventually reaches an upper bound of $0.381020$ at E49. Figure~\ref{fig:discovery-topology} traces these three learning branches. The Policy Archive thus supports both immediate proposal generation and new learning branches (Appendix~\ref{sec:batch-frontier-origin}).

In these nine runs, the selectors produce different policy trees. Uniform repeatedly reopens older states, producing shallow, highly branched genealogies across all three tasks. ScorePUCT primarily extends recent states on AC1 and Erd\H{o}s, producing long, near-single-chain genealogies. ProgressEMA changes this balance with the task: it revisits earlier policies frequently on CP26, combines reopening with continued development on AC1, and follows deeper branches on Erd\H{o}s. Only ProgressEMA is best or tied for best on every task at 50 updates. The same archive design supports different search paths under different allocation strategies. Appendix~\ref{sec:selector-process-topology} reports the complete nine-trajectory genealogies and allocation statistics.
\FloatBarrier

\Needspace{19\baselineskip}
\section{Discussion and Limitations}

\paragraph{Coupled search dynamics and online allocation.}
The Solution Archive changes generation contexts, while the Policy Archive preserves alternative starting points for learning. Common-archive probes show that saved policies can change their relative proposal quality under later contexts. The matched AC1 S0 controls support the benefit of continuing historical policies, and the fixed-archive diagnostic finds larger one-step gains for high-progress than low-progress parents at the three tested snapshots. ProgressEMA provides a lightweight online rule for allocating continuation updates; learning context-conditioned allocation from evolving archive states is a natural direction for future work.

\paragraph{Empirical scope.}
Our evaluation uses one Qwen3-8B backbone across three mathematical discovery tasks. The matched historical-continuation controls and selector ablations are on AC1 S0, and the fixed-archive diagnostic also uses AC1. The AC1 S1 result in Appendix~\ref{sec:ac1-continuation-controls} favors Latest-only-extra; broader seed, task, and model coverage is needed.

\Needspace{11\baselineskip}
\section{Conclusion}

PAST introduces a search procedure to select the starting state for each test-time policy update. By retaining historical trainable states and continuing them under the current Solution Archive, it organizes test-time learning beyond a single chain while retaining accumulated discoveries. ProgressEMA provides a lightweight online instance of this framework. Across three discovery tasks, it reaches better frontiers than Current-only and UG-TTT at the shared update horizon; at matched rollout caps, it ties both on CP26 and remains better on AC1 and Erd\H{o}s. On AC1 S0, continuing historical policies outperforms the two matched sampling controls, while single-seed ablations favor combining observed capability with delayed progress. Together, these findings support treating historical trainable states as reusable search resources alongside discovered solutions.

\clearpage
\section*{Reproducibility Statement}

We release the PAST implementation at \mbox{\url{https://github.com/cnfjlhj/PAST}}. The repository includes the candidate-generation, task-evaluation, and test-time training pipeline, the Policy Archive and continuation selectors (including ProgressEMA), and the Current-only and UG-TTT implementations. It provides launch scripts and configurations for all three tasks, CUDA and Ascend setup guidance, and tests for archive updates, policy selection, state persistence, and task evaluators. Original PAST contributions are released under the MIT License. The \href{https://cnfjlhj.github.io/PAST/}{project~page} presents the discovery trajectories and an interactive demonstration.

Task-specific verifiers score generated candidates. The Method and Appendix describe how we store and restore policy states, select continuation policies, sample candidates, and account for rollouts. They also specify the model, optimizer, and hyperparameters. Generation, evaluation, lineage, update, and rollout records underpin the reconstructed trajectories and batch-resolved analyses.

\section*{AI Use Statement}

We used the generative AI tool OpenAI Codex solely to assist with language editing and polishing of author-written text, including improving clarity, grammar, and readability. We did not use generative AI tools for literature retrieval or identification, research ideation or execution, methodological or experimental design, interpretation of results, or drafting substantive sections of the paper. All technical content, arguments, and initial drafts were produced by the authors. We reviewed all AI-assisted edits and take full responsibility for the final content of this work.

\section*{Acknowledgments}
This work was supported in part by the Natural Science Basic Research Program of Shaanxi under Grant~2025JC-QYCX-060 and in part by the Fundamental Research Funds for the Central Universities under Grant~QTZX26124. We thank Ruqi Chen for his helpful feedback on the manuscript.

\nocite{bradley2023qdaif,virk2026swarmresearch,liu2026evox,chen2026selfevolve,liu2026escherloop,yu2026eve}
\bibliography{references}
\bibliographystyle{iclr2027_conference}

\FloatBarrier
\appendix
\suppressfloats[t]
\FloatBarrier
\section{Supplementary Results and Discovery Timing}
\label{sec:matched-budget-details}

Appendix A reports budget comparisons, replication results, continuation diagnostics, and the timing of frontier improvements.

\subsection{Extended Baselines at Matched Task-Level Rollout Totals}
\label{sec:matched-rollout-comparison}

Each completed baseline epoch generates 64 candidates. We extend Current-only and UG-TTT to 92, 85, and 71 epochs on CP26, AC1, and Erd\H{o}s, respectively, keeping their native configurations fixed. Table~\ref{tab:cross-task-main}(b) compares the best scores within the corresponding caps of 5,888, 5,440, and 4,544 rollouts.

\paragraph{CP26 rollout accounting.} The primary CP26 ProgressEMA run (R2) continued from a ScorePUCT archive and sampler checkpoint saved after its E5 historical batch, rather than at the intended pre-batch split. The inherited batch contained 64 candidates, of which 16 were retained and supplied all eight solution parents for the next fresh batch. The final best program also descends from this batch. Including these candidates, the 50-update run uses 5,952 effective rollouts (5,888 recorded + 64 inherited). It reaches a score of 2.635983085 by E26 at 3,136 effective rollouts, within both the 3,200 and 5,888 rollout caps. We therefore report R2 as a shared-archive continuation run.

On AC1, UG-TTT generated 5,504 candidates including a 64-candidate retry at E72. The first attempt ran out of memory after evaluation and its streaming-MI state carried over. Counting both attempts leaves the best score at the 5,440 cap unchanged at 1.509747448, first reached at E49.

\begin{figure}[!htbp]
  \centering
  \includegraphics[width=\textwidth]{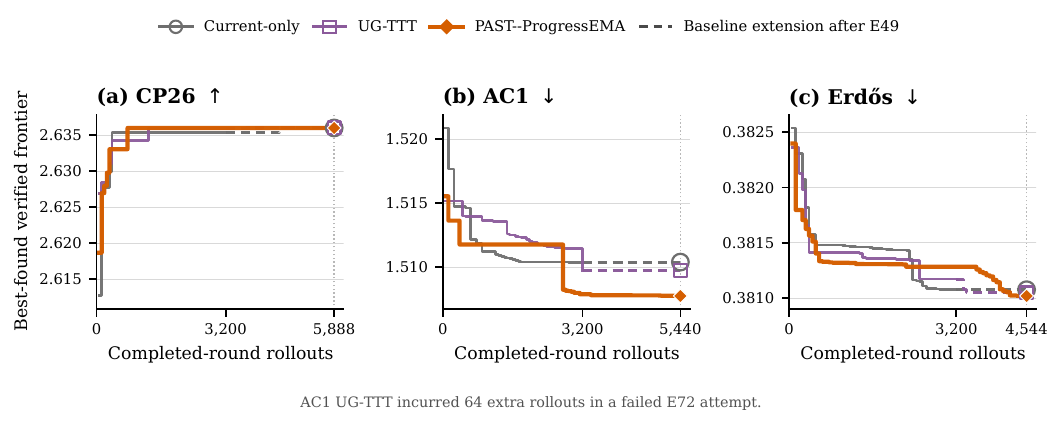}
  \caption{\textbf{Frontiers by completed-round rollouts.} Curves show recorded rollout counts; effective budget accounting follows Appendix~\ref{sec:matched-rollout-comparison}. Dashed segments extend the baselines beyond E49. Table~\ref{tab:cross-task-main}(b) uses the adjusted caps described above.}
  \label{fig:matched-rollout-curves}
\end{figure}

\FloatBarrier
\subsection{Multi-Seed Replication at 50 Updates}
\label{sec:seed-replication}

\begin{figure}[!htbp]
\centering
\includegraphics[width=\linewidth]{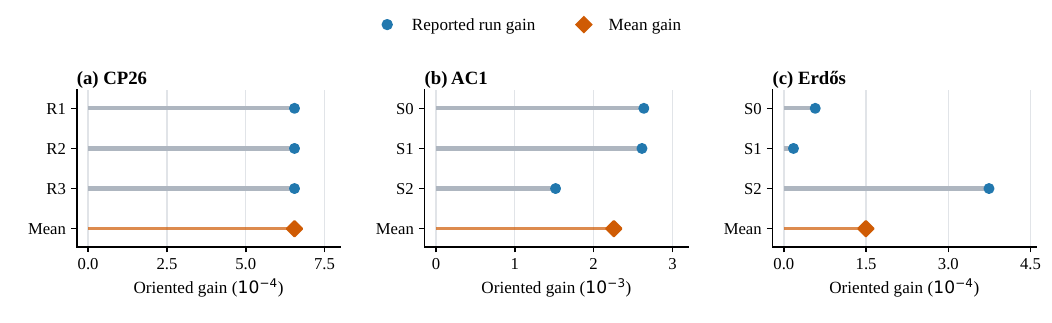}
\caption{\textbf{50-update gains over Current-only.} For CP26, each PAST result is compared with the Current-only mean (descriptive, not seed-paired). AC1 and Erd\H{o}s use paired sampling seeds. Diamonds denote mean gains. Positive values favor PAST; the axes use task-specific scales.}
\label{fig:seed-replication-gains}
\end{figure}

We compare Current-only and PAST--ProgressEMA after 50 optimizer updates. On AC1 and Erd\H{o}s, both methods use the same sampling offsets for S0, S1, and S2: $0$, $10^7$, and $2\times10^7$. We report paired seed comparisons on these tasks and descriptive CP26 results by within-method run index (R1--R3). PAST--ProgressEMA improves in all nine reported comparisons (Table~\ref{tab:seed-replication}, Figure~\ref{fig:seed-replication-gains}). Current-only generates 3,200 candidates per run; PAST rollout totals vary with historical continuation.

\begin{table}[!htbp]
\centering\small
\caption{\textbf{Verified frontiers after 50 updates.} Bold marks the better displayed result. Means and sample SDs use scores before rounding. CP26 runs are summarized descriptively by method.}
\label{tab:seed-replication}
\setlength{\tabcolsep}{5pt}
\begin{tabular}{@{}llrrr@{}}
\toprule
Task & Run/seed/stat. & Current-only & PAST--ProgressEMA & PAST rollouts \\
\midrule
\multirow{4}{*}{CP26 $\uparrow$} & R1 & 2.635328412 & \textbf{2.635983085} & 6,272 \\
 & R2 & 2.635328412 & \textbf{2.635983085} & 5,952 \\
 & R3 & 2.635328412 & \textbf{2.635983085} & 6,144 \\
 & Mean & 2.635328412 & 2.635983085 & 6,122.67 \\
\midrule
\multirow{5}{*}{AC1 $\downarrow$} & S0 & 1.510404336 & \textbf{1.507766741} & 5,440 \\
 & S1 & 1.515593909 & \textbf{1.512980523} & 5,824 \\
 & S2 & 1.509315989 & \textbf{1.507798697} & 4,672 \\
 & Mean & 1.511771412 & 1.509515320 & 5,312.00 \\
 & Sample SD & 0.003354809 & 0.003000996 & 586.57 \\
\midrule
\multirow{5}{*}{Erd\H{o}s $\downarrow$} & S0 & 0.381077078 & \textbf{0.381019863} & 4,544 \\
 & S1 & 0.380998042 & \textbf{0.380980494} & 6,016 \\
 & S2 & 0.381397757 & \textbf{0.381023583} & 5,056 \\
 & Mean & 0.381157625 & 0.381007980 & 5,205.33 \\
 & Sample SD & 0.000211681 & 0.000023876 & 747.28 \\
\bottomrule
\end{tabular}
\end{table}

\FloatBarrier
\subsection{Replication Under a Common Rollout Cap}
\label{sec:rollout-seeds}

We stop each trajectory at its last complete round within 3,200 rollouts. Current-only reaches the cap exactly. If a PAST round would add two batches at 3,136, the next complete round would end at 3,264, so we retain the frontier at 3,136.

\begin{table}[!htbp]
\centering\small
\caption{\textbf{Verified frontiers under a 3,200-rollout cap.} Current-only uses 3,200 rollouts per run. The last column gives the PAST cutoff or win count. Bold marks the better displayed frontier. AC1 and Erd\H{o}s are seed-paired; CP26 R1--R3 are descriptive row indices.}
\label{tab:cap-runs}
\begin{tabular}{@{}llrrr@{}}
\toprule
Task & Run/seed & Current-only & PAST--ProgressEMA & PAST rollouts / wins \\
\midrule
\multirow{4}{*}{CP26 $\uparrow$} & R1 & 2.635328412 & \textbf{2.635983085} & 3,200 \\
 & R2 & 2.635328412 & \textbf{2.635983085} & 3,136 \\
 & R3 & 2.635328412 & \textbf{2.635983085} & 3,136 \\
 & Mean & 2.635328412 & 2.635983085 & 3/3 wins \\
\midrule
\multirow{4}{*}{AC1 $\downarrow$} & S0 & 1.510404336 & \textbf{1.507895931} & 3,200 \\
 & S1 & 1.515593909 & \textbf{1.512980523} & 3,136 \\
 & S2 & 1.509315989 & \textbf{1.507798721} & 3,200 \\
 & Mean & 1.511771412 & 1.509558392 & 3/3 wins \\
\midrule
\multirow{4}{*}{Erd\H{o}s $\downarrow$} & S0 & \textbf{0.381077078} & 0.381282984 & 3,136 \\
 & S1 & 0.380998042 & \textbf{0.380980494} & 3,200 \\
 & S2 & 0.381397757 & \textbf{0.381030065} & 3,136 \\
 & Mean & 0.381157625 & 0.381097848 & 2/3 wins \\
\bottomrule
\end{tabular}
\end{table}

Under this cap, PAST--ProgressEMA has a better frontier in all three paired AC1 comparisons and two of three paired Erd\H{o}s comparisons, and all three descriptive CP26 comparisons (Table~\ref{tab:cap-runs}). On Erd\H{o}s S0, its upper bound improves from 0.381282984 at 3,136 rollouts to 0.381019863 at 4,544 rollouts, overtaking Current-only's 50-update result (0.381077078).

\FloatBarrier
\subsection{Continuation Controls, Selector Ablations, and Sensitivity}
\label{sec:ac1-continuation-controls}

\paragraph{Single-seed controls.}
The matched AC1 S0 controls (Table~\ref{tab:allocation}) use 28 direct batches and the same schedule of 22 extra batches, totaling 3,200 candidates. Frozen-history generates the extra proposals from historical policies; Latest-only-extra uses the latest policy. Both train only the latest policy on its own on-policy data. ProgressEMA revisits the initial policy 21 times and a trained historical policy once, restoring its corresponding adapter and optimizer state in that instance. The selector comparison (Table~\ref{tab:ac1-all-selectors}) instead matches the rollout cap, not the update schedule.
\begin{table}[H]
\centering\small
\caption{\textbf{Selector ablations on AC1 S0 under a 3,200-rollout cap.} Uniform stops at 3,136 under the complete-round rule; including the next direct batch leaves its frontier unchanged.}
\label{tab:ac1-all-selectors}
\begin{tabular}{@{}llr@{}}
\toprule
Method & Policy use or selection signal & Upper bound $\downarrow$ \\
\midrule
PAST--ProgressEMA & Historical proposals and continuation & \textbf{1.507896} \\
\midrule
Uniform & Uniform over eligible policies & 1.508499 \\
Progress-only & Delayed progress only & 1.509323 \\
Capability-only & Best observed checkpoint & 1.510974 \\
ScorePUCT & Score-based PUCT & 1.512072 \\
\bottomrule
\end{tabular}
\end{table}

\paragraph{Additional AC1 S1 observation.}
With different schedules under the same cap, Latest-only-extra reaches 1.511221 at 3,200 rollouts and ProgressEMA reaches 1.512981 at 3,136.

\paragraph{Sensitivity on AC1.}
Table~\ref{tab:ac1-progress-sensitivity} varies either $\rho$ or $\eta$ while holding the other parameter at its default. Each run ends at the last complete round within the 3,200-rollout cap. Reducing $\rho$ from 0.7 to 0.3 shifts selection toward delayed progress. This setting improves the mean upper bound over Current-only, although Current-only performs better on S0. Reducing $\eta$ from 0.95 to 0.8 gives earlier progress observations more weight. It yields the lowest mean across the three seeds, driven by the improvement on S1.

\begin{table}[!htbp]
\centering
\small
\setlength{\tabcolsep}{4pt}
\caption{ProgressEMA sensitivity on AC1 under a 3,200-rollout cap. Lower is better. The default mean uses unrounded scores.}
\label{tab:ac1-progress-sensitivity}
\begin{tabular}{@{}lrrrr@{}}
\toprule
Configuration & S0 & S1 & S2 & Mean $\downarrow$ \\
\midrule
Current-only & 1.510404 & 1.515594 & 1.509316 & 1.511771 \\
PAST ($\rho=0.7$, $\eta=0.95$) & 1.507896 & 1.512981 & 1.507799 & 1.509558 \\
PAST ($\rho=0.3$, $\eta=0.95$) & 1.512710 & 1.509331 & 1.509032 & 1.510358 \\
PAST ($\rho=0.7$, $\eta=0.8$) & 1.508888 & 1.508577 & 1.509421 & 1.508962 \\
\bottomrule
\end{tabular}
\end{table}

\FloatBarrier
\subsection{Fixed-Solution Archive Continuation Diagnostic}
\label{sec:fixed-sa-diagnostic}

At each of three AC1 branch points (13, 20, and 31), we select a high-progress and a low-progress historical parent using their progress EMA values recorded before the diagnostic. We hold the Solution Archive fixed across the two parents. Each parent undergoes three independent one-step continuations. Each continuation restores the parent's adapter and matching optimizer state and performs one update on 64 fresh on-policy rollouts.

We evaluate each unchanged parent and its children on the same eight solution contexts, using 128 fresh rollouts per state, separate from training. For each parent, we subtract the mean of its three children's best-of-128 upper bounds from its own best-of-128 upper bound. Positive values indicate improvement. The standard deviation in Table~\ref{tab:fixed-sa-diagnostic} measures variation across the three continuations of a given parent.

At branches 20 and 31, the two parents start from the same upper bound. The differences in mean child performance therefore translate directly into gain differences of $+0.001016$ and $+0.000568$, respectively. At branch 13, the high-progress parent already achieves a tighter upper bound before the update. Its advantage in one-step gain is still the largest of the three comparisons ($+0.003082$) after accounting for that initial difference.

\Needspace{6\baselineskip}
\subsection{Hybrid: Combining Same-Stage and Temporal Reuse}
\label{sec:hybrid-results}

Hybrid combines UG-TTT's five-member same-stage LoRA ensemble with PAST's historical-policy continuation. We evaluate this combination on all three discovery tasks.

\begin{table}[!htbp]
\centering
\small
\setlength{\tabcolsep}{4.5pt}
\caption{Hybrid evaluation on three discovery tasks. The comparison matches the 50-epoch horizon. Actual rollout totals may differ across methods. Higher is better for CP26 and lower is better for AC1 and Erd\H{o}s. Bold marks the best result on each task.}
\label{tab:hybrid-results}
\begin{tabular}{@{}lrrr@{}}
\toprule
Method & CP26 $\uparrow$ & AC1 $\downarrow$ & Erd\H{o}s $\downarrow$ \\
\midrule
UG-TTT & $2.635896$ & $1.509747$ & $0.381172$ \\
PAST--ProgressEMA & $\mathbf{2.635983}$ & $\mathbf{1.507767}$ & $0.381020$ \\
Hybrid & $2.631937$ & $1.509119$ & $\mathbf{0.380972}$ \\
\bottomrule
\end{tabular}
\end{table}

In the evaluated configurations, Hybrid outperforms both individual methods on Erd\H{o}s, lies between them on AC1, and trails both on CP26; combining same-stage ensemble search with temporal continuation therefore does not guarantee additive gains.

\Needspace{14\baselineskip}
\subsection{Phase Structure of Epoch Trajectories}

Table~\ref{tab:frontier-timing} tracks the running best score over direct batches only. The cumulative frontier in Figure~\ref{fig:cross-task-frontier-and-batch} also includes fresh batches from historical policies. For each trajectory, we normalize the improvement from E0 to E49 to $100\%$ and report the fraction reached by E10 and E25. For Current-only and UG-TTT, E49 is the 50-update checkpoint of the extended trajectories in Appendix~\ref{sec:matched-rollout-comparison}. For PAST--ProgressEMA and Hybrid, it is the final epoch.

\begin{table}[!htbp]
\centering
\small
\setlength{\tabcolsep}{4.2pt}
\caption{\textbf{Timing of direct-batch frontier improvements.} Gain shares are relative to each trajectory's own E0--E49 improvement. The last column gives the final epoch with an improvement of at least $10^{-6}$ in the task's original units.}
\label{tab:frontier-timing}
\begin{tabular}{llrrr}
\toprule
Task & Method & Gain by E10 & Gain by E25 & Last gain $\geq 10^{-6}$ \\
\midrule
\multirow{4}{*}{CP26} & Current-only & $100.0\%$ & $100.0\%$ & E5 \\
 & PAST--ProgressEMA & $100.0\%$ & $100.0\%$ & E9 \\
 & UG-TTT & $82.1\%$ & $100.0\%$ & E19 \\
 & Hybrid & $100.0\%$ & $100.0\%$ & E7 \\
\midrule
\multirow{4}{*}{AC1} & Current-only & $83.3\%$ & $98.7\%$ & E29 \\
 & PAST--ProgressEMA & $24.4\%$ & $95.9\%$ & E48 \\
 & UG-TTT & $21.7\%$ & $51.5\%$ & E49 \\
 & Hybrid & $95.5\%$ & $95.5\%$ & E49 \\
\midrule
\multirow{4}{*}{Erd\H{o}s} & Current-only & $72.4\%$ & $74.8\%$ & E46 \\
 & PAST--ProgressEMA & $78.2\%$ & $80.9\%$ & E46 \\
 & UG-TTT & $80.1\%$ & $84.4\%$ & E38 \\
 & Hybrid & $78.6\%$ & $97.3\%$ & E45 \\
\bottomrule
\end{tabular}
\end{table}

All four CP26 trajectories record their last gain of at least $10^{-6}$ by E19. Hybrid records its last such gain at E7 and finishes below both individual methods. On AC1, PAST--ProgressEMA reaches $24.4\%$ of its direct-batch improvement by E10 and $95.9\%$ by E25. Hybrid achieves most of its gain by E10. On Erd\H{o}s, all four trajectories improve after E25, and Hybrid reaches the best endpoint.

\FloatBarrier
\section{Optimizer Handling Across Tasks}
\label{sec:optimizer-handling}

When PAST--ProgressEMA revisits a historical policy, it restores the adapter and the corresponding AdamW first- and second-moment estimates (Matching). In the Fresh variant, each switch to a historical policy restores the adapter and initializes a new optimizer. We run each variant once per task for 50 optimizer updates, keeping the selector, model, and remaining training settings fixed.

\begin{table}[!htbp]
\centering
\small
\setlength{\tabcolsep}{3.6pt}
\caption{\textbf{Optimizer restoration in PAST--ProgressEMA after 50 updates.} $\Delta$ is Matching minus Fresh in the original task metric. Higher is better on CP26 and lower is better on AC1 and Erd\H{o}s. Rollouts follow the budget accounting in Appendix~\ref{sec:matched-rollout-comparison}. Bold indicates the better endpoint at the displayed precision.}
\label{tab:optimizer-cross-task}
\begin{tabular}{lrrrr}
\toprule
Task & Matching & Fresh & $\Delta$ & Rollouts (M/F) \\
\midrule
CP26 $\uparrow$ & $2.635983085$ & $2.635983085$ & numerical tie & $5{,}952/6{,}016$ \\
AC1 $\downarrow$ & $\mathbf{1.507766741}$ & $1.509772571$ & $-0.002006$ & $5{,}440/6{,}144$ \\
Erd\H{o}s $\downarrow$ & $0.381019863$ & $\mathbf{0.380954746}$ & $+0.000065117$ & $4{,}544/4{,}800$ \\
\bottomrule
\end{tabular}
\end{table}

Matching achieves a tighter upper bound on AC1, while Fresh achieves a tighter upper bound on Erd\H{o}s. On CP26, the two frontiers agree to nine decimal places. Each comparison covers a single pair of trajectories with different rollout totals (Table~\ref{tab:optimizer-cross-task}).

\subsection{Controlled CP26 Branch-Point Intervention}

At E26, both variants restore the same historical adapter under the same Solution Archive. Matching restores its AdamW state and Fresh initializes a new optimizer. After one update, we evaluate the two resulting policies at 64 rollout positions with sampling seeds matched across variants.

\begin{table}[!htbp]
\centering
\small
\setlength{\tabcolsep}{3.5pt}
\caption{Controlled CP26 E26 intervention. Difference is matching minus fresh. Candidate best considers only newly generated post-update candidates; retained frontier also includes the existing Solution Archive.}
\label{tab:optimizer-intervention}
\begin{tabular}{@{}lrrrl@{}}
\toprule
Metric & Matching & Fresh & Difference & Scope \\
\midrule
Mean reward & $1.9605$ & $1.6327$ & $+0.328$ & E26 candidates \\
Validity & $.9844$ & $.8594$ & $+.1250$ & E26 candidates \\
Candidate best & $2.635983085$ & $2.635977397$ & $+5.69\times10^{-6}$ & E26 candidates \\
Retained frontier & $2.635983085$ & $2.635983085$ & numerical tie & E26 archive \\
\bottomrule
\end{tabular}
\end{table}

At E26, Matching yields 63 valid candidates out of 64, compared with 55 for Fresh. Mean reward is also higher with Matching (1.9605 vs.\ 1.6327). The best observed new candidate scores slightly higher with Matching, while the retained frontiers agree to nine decimal places (Table~\ref{tab:optimizer-intervention}).

One Fresh evaluation timed out. Using all 64 positions as the denominator, even if we count the timeout as valid and assign it the geometric upper bound $\sqrt{26/\pi}$, Matching retains a mean reward advantage of more than $0.282$ and a validity advantage of $7/64$. These results describe candidate quality at this branch point. The full trajectories in Table~\ref{tab:optimizer-cross-task} show no consistent advantage for either variant across tasks.

\FloatBarrier
\section{Historical-Policy Opportunity: Existence, Budget Dependence, and Exploitability}
\label{sec:historical-policy-opportunity}

The following frozen probes examine context dependence, budget dependence, and the reliability of policy rankings. They measure proposal behavior without further training; the optimizer interventions above address what happens after an update.

\subsection{Cross-Task Frontier Recalibration}

\begin{figure}[!htbp]
  \centering
  \includegraphics[width=\textwidth]{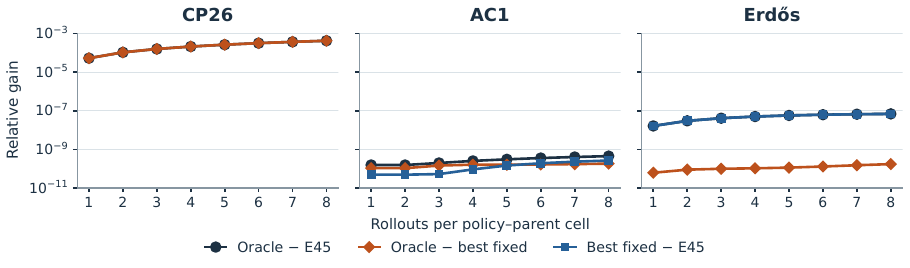}
  \caption{\textbf{Expected gains when retaining the parent.}
  Total gain over E45 (black) equals the gain from the best fixed checkpoint (blue) plus the gain from per-parent selection (orange). Gains are divided by the mean absolute parent objective. The log scale omits zeros. On CP26, E45 is always best among fixed checkpoints, so black and orange coincide. On Erd\H{o}s, black and blue nearly coincide.}
  \label{fig:cross-task-budget-opportunity}
\end{figure}

We apply the six-checkpoint protocol described for CP26 in Appendix~\ref{sec:cp26-frozen-probe} to AC1 and Erd\H{o}s. Both are minimization tasks, so each batch frontier is the lowest valid verifier objective and signed gain is parent objective minus candidate objective. The Base checkpoint's best valid batch frontier improves from $1.520873$ to $1.510404$ on AC1 and from $0.382538$ to $0.381077$ on Erd\H{o}s when re-evaluated under the final archive. These correspond to relative recalibrations of $0.688\%$ and $0.382\%$, respectively, compared with $0.780\%$ on CP26. On both tasks, the checkpoints reach nearly identical batch frontiers under the final archive. Figure~\ref{fig:cross-task-budget-opportunity} shows that selecting a checkpoint separately for each parent yields much smaller gains over the best fixed checkpoint than on CP26.

\begin{figure}[!htbp]
  \centering
  \includegraphics[width=0.94\textwidth]{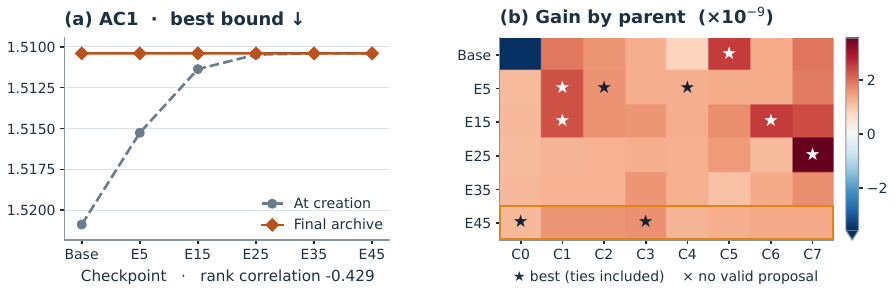}
  \vspace{0.35em}
  \includegraphics[width=0.94\textwidth]{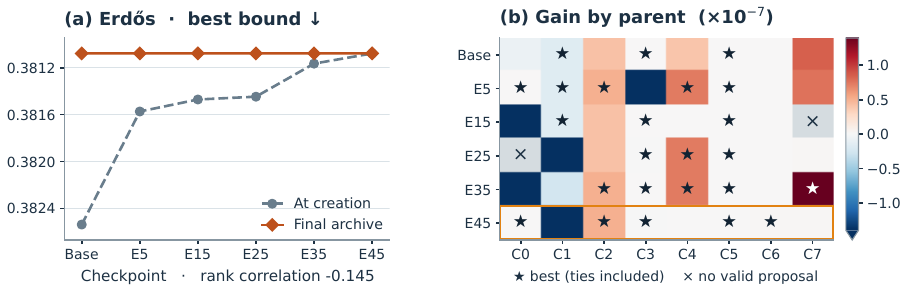}
  \caption{\textbf{Archive-conditioned frontier recalibration on AC1 and Erd\H{o}s.}
  Top: AC1; bottom: Erd\H{o}s. \textbf{(a)} Best valid objective at creation and under the final archive. Lower objective values appear higher on the inverted axis. \textbf{(b)} Each cell shows the parent objective minus the best valid objective in eight proposals. Warm colors indicate improvement, cool colors regression, and gray crosses no valid proposal. Stars mark the best checkpoint per parent, including ties within numerical tolerance. The orange outline marks E45.}
  \label{fig:ac1-erdos-archive-recalibration}
\end{figure}

\subsection{Existence: Policy Complementarity under a Common Context}
\label{sec:cp26-frozen-probe}

This diagnostic freezes six checkpoints---Base, E5, E15, E25, E35, and E45---from one complete 50-epoch CP26 Current-only trajectory and places them under the same epoch-49 final Solution Archive. E5 denotes the policy after five optimizer updates, with the other labels following the same convention. We fix eight solution parents and generate eight fresh rollouts with shared seeds in every policy--parent cell, using a $10^6$ seed offset independent of the training trajectory, for $6\times8\times8=384$ generations. Policy weights and the Solution Archive remain fixed throughout the probe.

\begin{table}[!htbp]
\centering
\small
\setlength{\tabcolsep}{4.5pt}
\caption{Local birth maxima and common-final-context aggregates for six frozen checkpoints.
Valid is the legal fraction among 64 fresh rollouts. Improved counts contexts in which the best proposal exceeds the parent by more than $10^{-12}$.}
\label{tab:frozen-checkpoints}
\begin{tabular}{lrrrrr}
\toprule
Policy & Local max & Final max & Valid & Median valid & Improved \\
\midrule
Base & $2.612660$ & $2.633035$ & .625 & $2.626930$ & 2 \\
E5   & $2.635328$ & $2.635328$ & .781 & $2.625892$ & 1 \\
E15  & $2.627955$ & $2.627955$ & .766 & $2.626930$ & 1 \\
E25  & $2.627955$ & $2.629628$ & .813 & $2.626930$ & 1 \\
E35  & $2.628037$ & $2.629628$ & .875 & $2.626930$ & 1 \\
E45  & $2.629729$ & $2.633035$ & .891 & $2.626930$ & 2 \\
\bottomrule
\end{tabular}
\end{table}

The Spearman correlation between local-maximum and final-context rankings is
$0.492592\approx0.493$; the corresponding correlation for validity rankings is
$0.516100\approx0.516$. For C0--C7 the starred policies in Figure~\ref{fig:motivation} are E5, E45, E25, E35, E45, E15, Base, and E15. At C5, E15 and E25 have the same best proposal score, but all six policies fall short of the parent. Thus a policy can win a column without advancing the retained frontier. E45 has the highest mean retained gain.

\subsection{Budget Dependence under Two Opportunity Estimands}

\begin{figure}[!htbp]
  \centering
  \includegraphics[width=\textwidth]{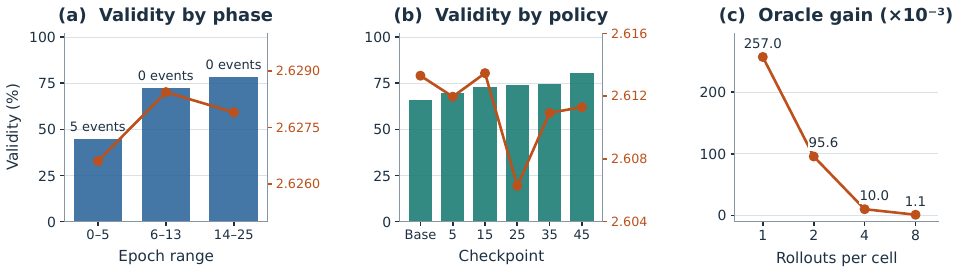}
  \caption{\textbf{Validity increases across CP26 checkpoints, while the hindsight gain in proposal utility falls as the rollout budget grows.}
  (a) In a 26-epoch CP26 Current-only prefix, validity rises but no frontier events occur after E5. Labels count events and the line shows the mean batch best (right axis).
  (b) The 3,072-rollout retrospective cross-stage probe evaluates six frozen checkpoints under four Solution Archive contexts. Validity rises across checkpoints, while mean score conditional on validity (line, right axis) varies non-monotonically.
  (c) The hindsight gain from choosing a policy separately for each context--parent pair falls as the rollout budget $k$ grows (Table~\ref{tab:opportunity-by-budget}).}
  \label{fig:reachability-budget}
\end{figure}
\paragraph{Proposal-utility opportunity in a larger CP26 cross-stage probe.}
We decompose checkpoint-stage effects in a retrospective design with 4 trajectory contexts, 6 policies, 16 solution parents per context, and 8 rollouts per policy--parent cell, for $4\times6\times16\times8=3{,}072$ generations. The \texttt{all\_policies} protocol evaluates every checkpoint in every context, including E25/E35/E45 under early Solution Archives. For valid rollouts let $U$ be the verifier score and set $U=0$ for invalid rollouts, so that
\[
    \mathbb{E}[U]
    =P(\mathrm{valid})\,\mathbb{E}[\mathrm{score}\mid\mathrm{valid}].
\]
In Table~\ref{tab:reachability-decomposition}, $P(\mathrm{improve})$ is the rollout-level $P(\mathrm{valid}\land U>U_{\mathrm{parent}}+10^{-6})$; invalid rollouts count as non-improving.

\begin{table}[!htbp]
\centering
\small
\setlength{\tabcolsep}{4pt}
\caption{Rollout-weighted decomposition for six CP26 policies in the cross-stage proposal-utility probe. Each row contains 512 rollouts.}
\label{tab:reachability-decomposition}
\begin{tabular}{lrrrr}
\toprule
Policy & Validity & $\mathbb{E}[U]$ & Score $\mid$ valid & $P(\mathrm{improve})$ \\
\midrule
Base & $.6582$ & $1.7201$ & $2.6133$ & $.0215$ \\
E5   & $.6953$ & $1.8161$ & $2.6120$ & $.0371$ \\
E15  & $.7285$ & $1.9040$ & $2.6135$ & $.0371$ \\
E25  & $.7402$ & $1.9293$ & $2.6063$ & $.0254$ \\
E35  & $.7480$ & $1.9531$ & $2.6109$ & $.0469$ \\
E45  & $.8047$ & $2.1013$ & $2.6113$ & $.0410$ \\
\bottomrule
\end{tabular}
\end{table}

Across the 24 context--policy aggregates, the Pearson correlation between validity and expected utility is $0.999811$, while the correlation between validity and conditional valid score is $-0.191752$. In these aggregates, checkpoint-stage differences in expected utility track changes in validity much more closely than changes in the score conditional on validity.

For each context, parent, and policy, we average the best utility over all $k$-subsets of the eight rollouts. The hindsight oracle selects the policy with the highest such average separately for each of the 64 context--parent pairs. We then average the selected values across contexts for each repeated parent and give the 42 unique parents equal weight. We use the same weighting for E45.

\begin{table}[!htbp]
\centering
\small
\setlength{\tabcolsep}{5pt}
\caption{CP26 proposal utility by rollout budget. The context--parent oracle may choose different policies for the same parent in different contexts. Gain is relative to E45.}
\label{tab:opportunity-by-budget}
\begin{tabular}{rrrr}
\toprule
$k$ & Global E45 & Context--parent oracle & Oracle gain \\
\midrule
1 & $2.111925$ & $2.368881$ & $0.256956$ \\
2 & $2.506427$ & $2.601993$ & $0.095566$ \\
4 & $2.617416$ & $2.627463$ & $0.010046$ \\
8 & $2.627627$ & $2.628720$ & $0.001092$ \\
\bottomrule
\end{tabular}
\end{table}

For CP26 proposal utility, the hindsight oracle gap shrinks by approximately $235\times$ from $k=1$ to $k=8$. Checkpoint differences in the best proposal are most visible when each cell receives few attempts.

\paragraph{Gains when the archive retains the parent.}
Both probes select policies in hindsight. Here we compare per-parent selection with the best fixed checkpoint on CP26, AC1, and Erd\H{o}s. For each task, we evaluate six policies on eight parents. For each policy--parent pair, we average the best objective among the parent and $k$ proposals over all $\binom{8}{k}$ subsets of eight rollouts. These expected frontiers determine both selections.

As $k$ increases from 1 to 8, the routing gain in original units rises from $1.386\times10^{-4}$ to $1.109\times10^{-3}$ on CP26, from $1.599\times10^{-10}$ to $2.742\times10^{-10}$ on AC1, and from $2.338\times10^{-11}$ to $6.546\times10^{-11}$ on Erd\H{o}s. CP26 retains a much larger routing gain after normalization. On Erd\H{o}s, almost all the gain over E45 comes from using E35 as a fixed checkpoint.

\subsection{Exploitability: Portfolio Structure and Ranking Reliability}

Table~\ref{tab:policy-envelope-full} summarizes the CP26 frozen policy--context matrices
labeled A, B, and C by seed lane. Here we rank policies by their best valid score in eight proposals. Envelope gap compares
the context-wise oracle with the best fixed policy and latest regret compares it with E45.
The reversal fraction is the share of the 15 policy pairs that reverse order at least once across contexts. Winner entropy is the normalized Shannon entropy of the bootstrap winner distribution over six policies.

\begin{table}[!htbp]
\centering
\small
\setlength{\tabcolsep}{4pt}
\caption{Portfolio diagnostics for three frozen policy--context matrices.}
\label{tab:policy-envelope-full}
\begin{tabular}{lrrrrr}
\toprule
Matrix & Envelope gap & Latest regret & Reversal frac. & Context corr. & Winner entropy \\
\midrule
A & $.001578$ & $.001578$ & $1.000$ & $-.060$ & $.370$ \\
B & $.000217$ & $.001868$ & $1.000$ & $.022$ & $.436$ \\
C & $.001172$ & $.001494$ & $1.000$ & $.079$ & $.445$ \\
\bottomrule
\end{tabular}
\end{table}

Table~\ref{tab:two-scale-interaction} summarizes matrix A using either the best signed gain among eight proposals per cell or the positive improvement of each individual proposal over its parent.

\begin{table}[!htbp]
\centering
\small
\setlength{\tabcolsep}{5pt}
\caption{Two-scale sum-of-squares decomposition for the Seed A frozen matrix. The cell-summary
row contains $6\times8$ best-of-8 signed group-gain summaries; the per-rollout row contains all
384 observations. A single summary per cell leaves no within-cell residual to estimate (N/A).}
\label{tab:two-scale-interaction}
\begin{tabular}{lrrrr}
\toprule
Statistical unit & Policy & Parent & Interaction & Within-cell residual \\
\midrule
Best-of-8 signed group gain & $4.0\%$ & $17.9\%$ & $78.1\%$ & N/A \\
Per-rollout $u=\max(0,\mathrm{child}-\mathrm{parent})$ & $0.6\%$ & $2.2\%$ & $9.5\%$ & $87.7\%$ \\
\bottomrule
\end{tabular}
\end{table}

At the best-of-8 cell-summary level, policy--parent interaction accounts for $78.1\%$
of the observed sum of squares. With all rollouts retained, the within-cell residual
accounts for $87.7\%$. The two rows differ in both aggregation and utility.
With one best-of-eight value per cell, the interaction term also absorbs within-cell sampling variation.

We return to the 3,072-rollout probe to test ranking stability across samples and repeated parents.
Splitting each 8-rollout cell into two fixed 4-rollout halves gives a split-half
correlation of $0.0322$ for the utility-interaction residual, with top-policy agreement
of $18.75\%$, close to the six-policy chance level of $16.67\%$. Across 14 exact-state
repeated parents, the parent-equal policy-rank Spearman correlation is $0.0259$
with a 95\% parent-bootstrap interval of $[-0.1714,0.1980]$; winner agreement is $19.05\%$.
The selected winner thus varies substantially between repeated observations.

We perform leave-one-trajectory-out routing across the three frozen matrices.
Utility is each rollout's positive improvement relative to its parent, with invalid
rollouts set to zero. Evaluation aggregates 1,152 rollouts into 24 held-out solution contexts.

\begin{table}[!htbp]
\centering
\small
\setlength{\tabcolsep}{5pt}
\caption{Held-out routing across 24 contexts. Only the hindsight oracle selects policies using held-out outcomes. Mean EI averages positive gains over each context's parent. Oracle fraction is mean EI divided by oracle mean EI. Only the first maximizer in the order Base, E5, E15, E25, E35, E45 counts as an oracle hit. Uniform sampling has expected hit rate $1/6$.}
\label{tab:heldout-routing}
\begin{tabular}{lrrr}
\toprule
Selector & Mean EI & Oracle fraction & Oracle hit \\
\midrule
Latest E45 & $2.9291\times10^{-5}$ & $26.4\%$ & $8.3\%$ \\
Train-fold global best & $1.0527\times10^{-5}$ & $9.5\%$ & $16.7\%$ \\
Uniform random portfolio & $2.4050\times10^{-5}$ & $21.7\%$ & $16.7\%$ \\
Contextual ridge & $1.0527\times10^{-5}$ & $9.5\%$ & $16.7\%$ \\
Hindsight context oracle & $1.1103\times10^{-4}$ & $100\%$ & $100\%$ \\
\bottomrule
\end{tabular}
\end{table}

Contextual ridge and the train-fold global best both achieved a mean EI of $1.0527\times10^{-5}$,
below uniform sampling ($2.4050\times10^{-5}$) and E45 ($2.9291\times10^{-5}$).

Frozen policy rankings vary across contexts and repeated samples. On CP26, the proposal-utility gap is largest at small $k$, while the routing gain with parent retention grows with $k$ and is much larger than on AC1 or Erd\H{o}s. On held-out CP26 contexts, none of the tested routing rules achieved higher mean EI than E45. Section~\ref{sec:controlled-continuation} and Appendices~\ref{sec:ac1-continuation-controls}--\ref{sec:fixed-sa-diagnostic} examine how much historical policies gain from further training.

\FloatBarrier
\section{Process Evidence for Temporal Search}
\label{sec:selector-process-topology}

Sections~\ref{sec:program-family-evolution} and~\ref{sec:batch-frontier-origin} trace one primary ProgressEMA run per task. We track the best score retained in the Solution Archive separately from the best generated score in the recorded direct and historical batches. Section~\ref{sec:selector-topology-detail} compares all nine task--selector runs in Table~\ref{tab:cross-task-main}(a), using direct batches to count frontier events and recorded parent links to reconstruct policy trees.

\subsection{Program-Family Evolution}
\label{sec:program-family-evolution}

\begin{figure}[!htbp]
\centering
\includegraphics[width=\textwidth]{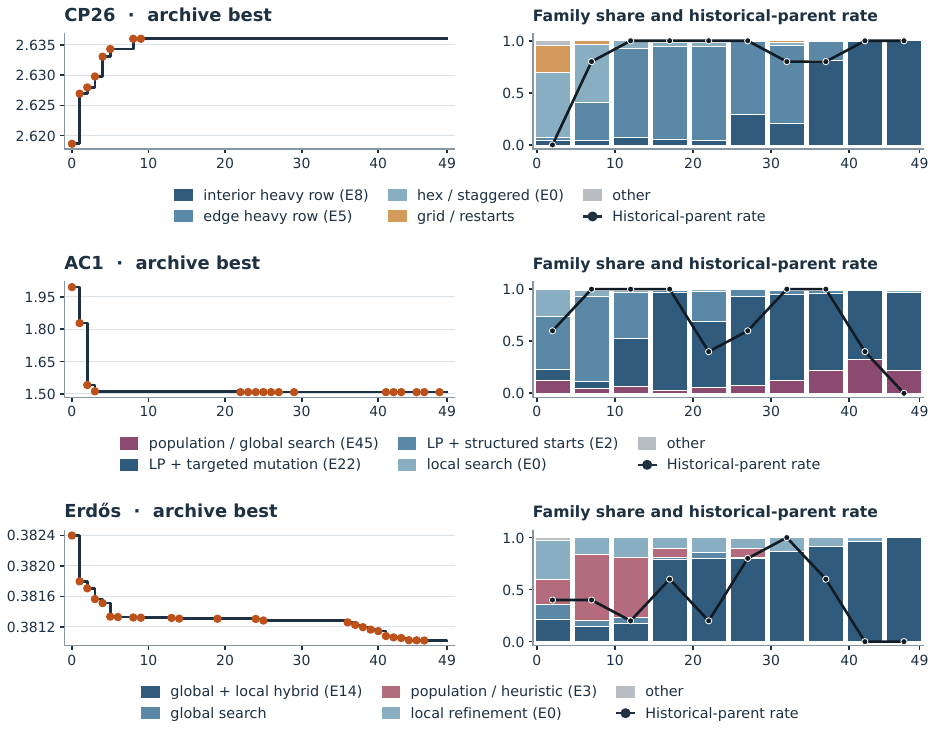}
\caption{Solution Archive evolution over 50 updates. Left: the best score in each end-of-round archive. Dots mark the initial score and improvements exceeding $10^{-6}$. Right: family shares among non-seed programs first recorded in each five-update bin. The black line gives the fraction of updates in each bin that start from a historical policy. Epoch labels identify the first marked archive-best value associated with each family.}
\label{fig:past-search-evolution}
\end{figure}

Figure~\ref{fig:past-search-evolution} tracks the stored frontier and Figure~\ref{fig:cross-task-frontier-and-batch} the generated frontier. These two frontiers capture different aspects of discovery and coincide at the end of all three primary trajectories. The CP26 stored frontier includes the shared-archive state described in Appendix~\ref{sec:matched-rollout-comparison}. On AC1, the best generated candidates at E0--E2 have fewer than 1,000 coefficients and therefore do not meet the archive-admission criterion.

We assign one deterministic family label to each admitted program from the reachable code path of its \texttt{run}, \texttt{main}, or top-level entry point. CP26 families distinguish hexagonal or staggered constructions, edge-heavy row layouts, interior-heavy row layouts, and grid or restart-based programs. AC1 families distinguish local search, LP with structured starts, LP with targeted mutation, and population or global search. Erd\H{o}s families distinguish local refinement, population or heuristic search, global search, and combined global--local search. More specific labels take precedence when a program contains multiple inherited helpers; representative early, middle, late, and frontier-linked programs were manually checked against their executed solver, initialization, and construction paths.

\subsection{Frontier Increments by Generating Batch}
\label{sec:batch-frontier-origin}

We attribute gains to the 248 batches recorded by ProgressEMA across the three runs. Each has 50 direct batches, plus 42 historical resampling batches on CP26, 35 on AC1, and 21 on Erd\H{o}s. Within each round, we process the direct batch first. We credit each batch with its improvement over the running best generated score, then divide by the total recorded generated-frontier improvement after the root evaluation. We classify each subsequent direct batch by the immediate training parent of the evaluated policy. A latest-parent update can still extend an earlier historical branch.

\begin{figure}[!t]
\centering
\includegraphics[width=\linewidth]{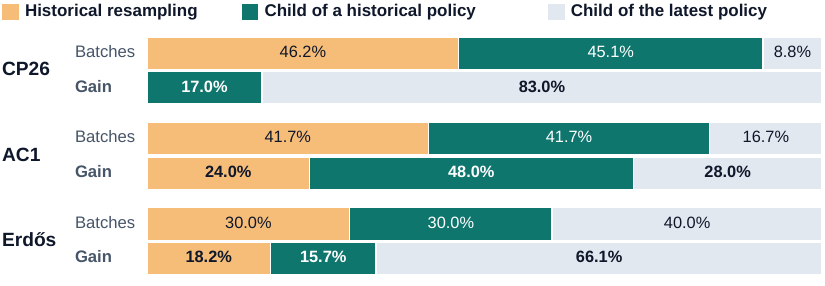}
\caption{\textbf{Batch allocation and gains in the best generated score.} Each pair of bars compares the shares of post-root batches and of total improvement in one ProgressEMA run. Each batch contains 64 candidates. The final update creates a child with no direct evaluation within the 50 rounds. On CP26, 42 historical resampling batches therefore correspond to 41 evaluated children of historical parents.}
\label{fig:batch-shares}
\end{figure}

Figure~\ref{fig:batch-shares} compares sampling allocation with the location of frontier gains. On AC1, historical resampling and children of historical policies each receive 35 batches; the children contribute nearly twice the gain. On Erd\H{o}s, each receives 21 batches, but resampling contributes slightly more. On CP26, the 42 historical batches contribute almost no immediate gain.

\begin{table}[!htbp]
\centering
\small
\setlength{\tabcolsep}{4pt}
\caption{Observed frontier improvement by generating batch. Each task uses one primary PAST--ProgressEMA trajectory. Entries are percentages of the recorded generated-frontier gain after root evaluation, assigned in execution order.}
\label{tab:batch-frontier-origin}
\begin{tabular}{@{}lrrr@{}}
\toprule
Generating batch & CP26 & AC1 & Erd\H{o}s \\
\midrule
Historical resampling & $0.00$ & $24.03$ & $18.25$ \\
Direct: child of historical parent & $16.98$ & $47.98$ & $15.68$ \\
Direct: child of latest parent & $83.02$ & $27.99$ & $66.08$ \\
\bottomrule
\end{tabular}
\end{table}

The total gains are $0.0173231180$ on CP26, $0.0077739127$ on AC1, and $0.0013781042$ on Erd\H{o}s. On CP26, historical resampling adds $2.03\times10^{-13}$, which rounds to $0.00\%$ of the gain. At E7, training from $P_4$ produces $P_8$. Its E8 direct batch raises the best score in the recorded ProgressEMA batches from $2.633035$ to $2.635977$ and the best score stored in the Solution Archive from $2.634292$ to $2.635977$ (Section~\ref{sec:search-dynamics}). Table~\ref{tab:batch-frontier-origin} credits the change in the generated score. Continuing $P_8$ yields a further $5.69\times10^{-6}$ at E9. On AC1, historical resampling at E3 advances the frontier by $0.0018679631$, and the direct evaluation of a historical-continuation child at E22 advances it by $0.0035296852$. The reconstructed terminal frontiers match the reported endpoints on all three tasks.

These shares describe where improvements occurred along the observed trajectories. Section~\ref{sec:controlled-continuation} and Appendix~\ref{sec:ac1-continuation-controls} compare historical continuation with frozen historical sampling and extra sampling from the latest policy under controlled budgets.

\subsection{Selector Allocation and Policy Topology}
\label{sec:selector-topology-detail}

Each trajectory ends with 51 policies: one root and 50 trained children. Excluding E0 root initialization, let $n_j$ count selections of policy $j$ over E1--E49 and define
\[
    H_{\mathrm{policy}}=-\sum_j p_j\log_2 p_j,
    \qquad p_j=\frac{n_j}{\sum_k n_k}.
\]
We normalize by $\log_2 50$, the entropy of a uniform distribution over the 50 policies eligible at the final decision.

\begin{table}[!htbp]
\centering
\small
\setlength{\tabcolsep}{5pt}
\caption{Allocation and direct-frontier events in nine PAST runs. Hist. counts historical selections among 49 decisions. Parents counts distinct policies selected at E1--E49. Events/1k counts gains of at least $10^{-6}$ in the running best over direct batches per 1,000 effective rollouts, as defined in Appendix~\ref{sec:matched-rollout-comparison}.}
\label{tab:selector-allocation}
\begin{tabular}{@{}llrrrr@{}}
\toprule
Task & Selector & Hist. & Parents & $H/\log_2 50$ & Events/1k \\
\midrule
CP26 & ProgressEMA & $42/49$ & 10 & $.493$ & $1.008$ \\
CP26 & ScorePUCT   & $30/49$ & 33 & $.872$ & $1.367$ \\
CP26 & Uniform     & $46/49$ & 23 & $.749$ & $.326$ \\
\midrule
AC1 & ProgressEMA & $35/49$ & 16 & $.522$ & $3.493$ \\
AC1 & ScorePUCT   & $8/49$  & 41 & $.930$ & $1.078$ \\
AC1 & Uniform     & $44/49$ & 25 & $.755$ & $1.330$ \\
\midrule
Erd\H{o}s & ProgressEMA & $21/49$ & 29 & $.792$ & $5.062$ \\
Erd\H{o}s & ScorePUCT   & $3/49$  & 46 & $.970$ & $1.474$ \\
Erd\H{o}s & Uniform     & $44/49$ & 25 & $.755$ & $2.826$ \\
\bottomrule
\end{tabular}
\end{table}

In these runs, ProgressEMA's historical-selection share falls from $85.7\%$ on CP26 to $71.4\%$ on AC1 and $42.9\%$ on Erd\H{o}s, while its direct-frontier event rate rises. Uniform revisits historical policies frequently but has a lower event rate than ProgressEMA on all three tasks at $10^{-6}$. ScorePUCT selects many distinct parents on AC1 and Erd\H{o}s, often by following the latest policy.

\begin{table}[!htbp]
\centering
\small
\setlength{\tabcolsep}{4pt}
\caption{Policy trees for the nine PAST runs, each with 51 nodes. Longest path counts policies from root to leaf. Branch points have at least two children. A historical return edge connects a selected earlier policy to the child trained from it.}
\label{tab:policy-tree-topology}
\begin{tabular}{@{}llrrrr@{}}
\toprule
Task & Selector & Longest path & Branch points & Leaves & Historical returns \\
\midrule
CP26 & ProgressEMA & 9 & 9 & 41 & 42 \\
CP26 & ScorePUCT   & 22 & 14 & 17 & 30 \\
CP26 & Uniform     & 7 & 13 & 28 & 46 \\
\midrule
AC1 & ProgressEMA & 12 & 7 & 35 & 35 \\
AC1 & ScorePUCT   & 43 & 6 & 9 & 8 \\
AC1 & Uniform     & 7 & 10 & 26 & 44 \\
\midrule
Erd\H{o}s & ProgressEMA & 22 & 9 & 22 & 21 \\
Erd\H{o}s & ScorePUCT   & 48 & 2 & 4 & 3 \\
Erd\H{o}s & Uniform     & 7 & 10 & 26 & 44 \\
\bottomrule
\end{tabular}
\end{table}

\begin{figure}[!htbp]
\centering
\includegraphics[width=\textwidth]{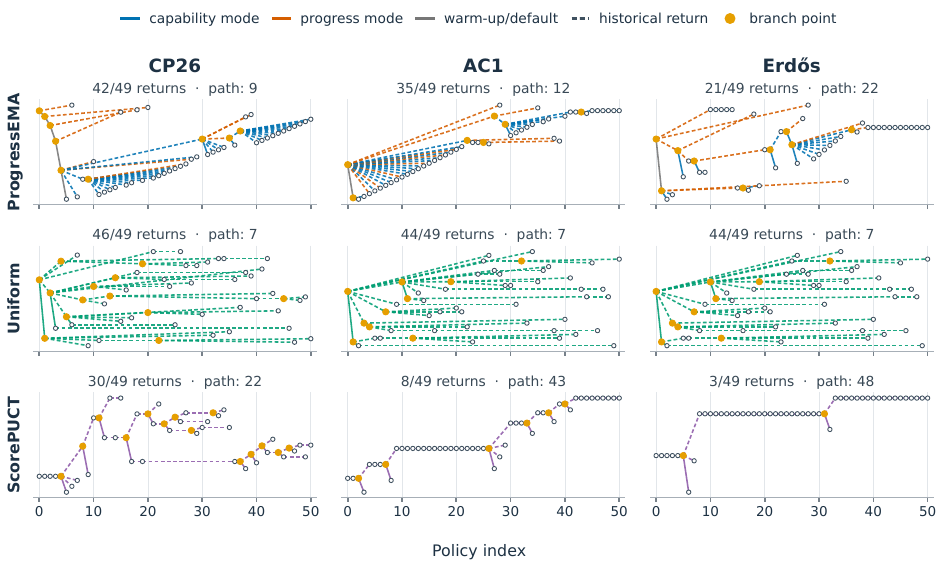}
\caption{Parent-link topology for all nine complete PAST trajectories. Columns are tasks and rows are selectors. Node $P_j$ is saved policy $j$; solid edges continue from the latest policy, dashed edges return to an earlier policy, and orange nodes are branch points. Each panel reports historical returns out of 49 decisions and the number of policies on the longest path, including the root. Vertical position only separates branches.}
\label{fig:progress-ema-policy-topology}
\end{figure}

In these runs, the longest paths contain 43 and 48 policies for ScorePUCT on AC1 and Erd\H{o}s, respectively, and seven for Uniform on each task. For ProgressEMA, the lengths are 9, 12, and 22 on CP26, AC1, and Erd\H{o}s. Each task--selector pair is represented by one trajectory.

\begin{table}[!htbp]
\centering
\small
\setlength{\tabcolsep}{4pt}
\caption{Direct-frontier event counts by minimum improvement. Effective rollouts, as defined in Appendix~\ref{sec:matched-rollout-comparison}, are the denominator for the rates in Table~\ref{tab:selector-allocation}.}
\label{tab:event-threshold-sensitivity}
\begin{tabular}{@{}llrrrrrr@{}}
\toprule
Task & Selector & Rollouts & $10^{-12}$ & $10^{-9}$ & $10^{-6}$ & $10^{-5}$ & $10^{-4}$ \\
\midrule
CP26 & ProgressEMA & 5,952 & 6 & 6 & 6 & 5 & 5 \\
CP26 & ScorePUCT   & 5,120 & 7 & 7 & 7 & 6 & 6 \\
CP26 & Uniform     & 6,144 & 3 & 3 & 2 & 2 & 2 \\
\midrule
AC1 & ProgressEMA & 5,440 & 20 & 20 & 19 & 12 & 4 \\
AC1 & ScorePUCT   & 3,712 & 4 & 4 & 4 & 4 & 4 \\
AC1 & Uniform     & 6,016 & 8 & 8 & 8 & 7 & 5 \\
\midrule
Erd\H{o}s & ProgressEMA & 4,544 & 34 & 34 & 23 & 14 & 4 \\
Erd\H{o}s & ScorePUCT   & 3,392 & 5 & 5 & 5 & 5 & 5 \\
Erd\H{o}s & Uniform     & 6,016 & 19 & 19 & 17 & 12 & 4 \\
\bottomrule
\end{tabular}
\end{table}

At thresholds of $10^{-6}$ and $10^{-5}$, ProgressEMA has the highest event rate on AC1 and Erd\H{o}s, while ScorePUCT leads on CP26 (Tables~\ref{tab:selector-allocation} and~\ref{tab:event-threshold-sensitivity}). At $10^{-4}$, ScorePUCT leads on all three tasks. On AC1, Uniform records more events than ScorePUCT (5 versus 4), but fewer per 1,000 rollouts (0.831 versus 1.078).

\FloatBarrier
\section{Task Definitions and Verifiers}
\label{sec:task-definitions}

All three tasks require an executable candidate construction. The cumulative generated frontier
tracks the best verifier-recomputed objective among valid candidates from direct and historical batches.
Archive-best statistics separately track retained constructions.

\phantomsection\label{sec:task-cp26}
\paragraph{Circle Packing 26 (CP26).}
The task places 26 non-overlapping circles in the unit square and maximizes
\[
    F_{\mathrm{CP26}}=\sum_{i=1}^{26} r_i.
\]
The verifier requires center and radius shapes $(26,2)$ and $(26,)$, finite real values,
$r_i\geq0$, every circle fully contained in $[0,1]^2$, and pairwise non-overlap,
allowing a numerical tolerance of $10^{-12}$ in boundary and pairwise-distance checks.
It recomputes the score directly from the radii. The prompt uses $2.636$ as a search target.

\paragraph{Autocorrelation 1 (AC1).}
The task searches for a nonnegative real sequence $a=(a_0,\ldots,a_{n-1})$ minimizing
\[
    J(a)=\frac{2n\,\max_j (a*a)_j}{\left(\sum_i a_i\right)^2},
\]
where $a*a$ is the full discrete self-convolution, with $2n-1$ entries.
The evaluator accepts a nonempty Python list of finite integer or floating-point values,
excluding booleans. For raw coefficients $x_i$, it sets $a_i=\min\{1000,\max\{0,x_i\}\}$
and requires $\sum_i a_i\geq0.01$. Paper tables report the verifier-recomputed raw bound,
where lower is better. The engine uses a reciprocal reward during training
(Appendix~\ref{sec:implementation}). Archive admission additionally requires
$1{,}000$ to $100{,}000$ coefficients.

\paragraph{Erd\H{o}s minimum-overlap problem.}
The task searches for a step function satisfying
\[
    h:[0,2]\to[0,1], \qquad \int_0^2 h(x)\,\mathrm{d}x=1
\]
and minimizes
\[
    C_5(h)=\max_{t\in[-2,2]}\int_{I_t} h(x+t)\bigl(1-h(x)\bigr)\,\mathrm{d}x,
    \qquad I_t=\{x\in[0,2]:x+t\in[0,2]\}.
\]
The evaluator checks dimensionality, length, finite real values, and the range $[0,1]$.
For $n$ equal-width pieces, when needed it rescales the sample sum to $n/2$ and checks the range again.
For the resulting samples $h_0,\ldots,h_{n-1}$, it computes
\[
    \widehat C_{5,n}(h)
    = \Delta x
      \max_{\ell\in\{-(n-1),\ldots,n-1\}}
      \sum_{\substack{0\le i<n\\0\le i+\ell<n}}
      h_{i+\ell}(1-h_i),
    \qquad \Delta x=\frac{2}{n}.
\]
This is the finite, non-circular full correlation implemented by
\texttt{np.correlate(h, 1-h, mode="full")}. The verifier checks the recomputed value against
the declared $C_5$ using \texttt{np.isclose} with \texttt{atol=1e-4} and NumPy's default relative
tolerance of $10^{-5}$. Both the archive and paper use the recomputed bound, where lower is better.
The Solution Archive admits variable-resolution constructions with at most $1{,}000$ piece values.

\FloatBarrier
\section{Implementation and Hyperparameters}
\label{sec:implementation}

\paragraph{Shared solution-search and training setup.}
Current-only and all PAST selectors share the solution-side PUCT, candidate generation, and adaptive entropic objective of TTT-Discover~\citep{yuksekgonul2026tttdiscover}. For every verifier-evaluated rollout $x$, the task reward recorded by the policy learner and continuation selectors is
\[
r(x)=
\begin{cases}
R(x), & x\text{ is valid on CP26},\\
1/(R(x)+10^{-8}), & x\text{ is valid on AC1 or Erd\H{o}s},\\
0, & x\text{ is invalid}.
\end{cases}
\]
Only verifier-valid candidates that also satisfy the task-specific archive-admission rules in Appendix~\ref{sec:task-definitions} can enter the Solution Archive. On a fresh run, the archive is initialized with eight task-provided root states, matching the eight solution-parent slots. Valid children are deduplicated using task-specific code or construction keys, and at most the two highest-valued children of each parent are retained. The initial roots are preserved; if the archive exceeds $1{,}000$ entries, the remaining non-root states are ranked by task-oriented archive value and truncated to capacity. Given a selected continuation state $z(v)$, solution-side PUCT chooses eight solution parents and generates $M=8$ candidates from each. For rewards $\{r_{g,j}\}_{j=1}^{M}$ from solution parent $g$, the adaptive inverse temperature $\beta_g$ satisfies
\begin{equation}
    p_{g,j}(\beta_g)
    =\frac{\exp(\beta_g r_{g,j})}
    {\sum_{\ell=1}^{M}\exp(\beta_g r_{g,\ell})},
    \qquad
    D_{\mathrm{KL}}\!\left(p_g(\beta_g)\,\|\,\mathrm{Unif}_M\right)
    \approx \log 2.
\end{equation}
Groups with constant recorded rewards are removed before this fit. If the target KL is not reached within the numerical search range, the implementation uses the largest searched inverse temperature.
The corresponding leave-one-out entropic advantage is
\begin{equation}
    A^{\mathrm{ent}}_{g,j}
    =\frac{\exp(\beta_g r_{g,j})}
    {\frac{1}{M-1}\sum_{\ell\neq j}\exp(\beta_g r_{g,\ell})}-1.
    \label{eq:ttt-entropic-advantage}
\end{equation}
After a KL adjustment relative to the base policy, this advantage enters the importance-ratio objective for one LoRA/optimizer update.

\begin{table}[!htbp]
\centering
\small
\setlength{\tabcolsep}{5pt}
\caption{Main configuration for Current-only and PAST, including selector-specific settings. Extended baseline budgets are listed in Table~\ref{tab:matched-resource-accounting}.}
\label{tab:main-hparams}
\begin{tabular}{ll}
\toprule
Component & Configuration \\
\midrule
Base model / context & Qwen3-8B / 32,768 tokens \\
Primary horizon & 50 epochs; one optimizer update per epoch \\
Direct generation & 8 parents $\times$ 8 rollouts; temperature 1.0 \\
Solution Archive & maximum 1,000 entries \\
Optimizer & AdamW; lr $4\times10^{-5}$; $(\beta_1,\beta_2)=(0.9,0.95)$ \\
Optimizer regularization & $\epsilon=10^{-8}$; weight decay 0; KL coefficient 0.1 \\
LoRA & rank 32; alpha 32; dropout 0 \\
LoRA targets & q/k/v/o, gate/up/down projections, and LM head \\
ProgressEMA (main runs) & $\rho=0.7$; $\eta=0.95$; selector seed 0 \\
ScorePUCT & exploration coefficient $c_{\mathrm{puct}}=1.0$ \\
\bottomrule
\end{tabular}
\end{table}

\paragraph{ProgressEMA schedule.}
The three primary PAST--ProgressEMA trajectories begin at the policy root and use $\rho=0.7$, $\eta=0.95$, and selector seed 0. Stochastic selector choices use this fixed seed, and ties follow a fixed creation-order and policy-identifier order. Equation~\eqref{eq:progress-ema} is updated after the child's direct evaluation finishes in the next round, and every selection uses the observations available at that time.

\paragraph{Policy Archive storage and checkpoint I/O.}
We measure the recoverable states in the completed PAST--ProgressEMA trajectory for each task by enumerating its files. Every trajectory contains one root node and 50 trained child nodes; each child stores a complete LoRA adapter and four-shard optimizer state. Across the tasks, one state occupies approximately 1.429 GB for the adapter and 1.108 GB for the optimizer, or 2.537 GB in total. The 50 saved child states occupy approximately 126.841 GB, the base model is shared by all nodes, and the Policy Archive metadata is smaller than 0.001 GB (all GB values use $10^9$ bytes). Let $S_{\mathrm{adapter}}$, $S_{\mathrm{opt}}$, and $S_{\mathrm{meta}}$ denote the adapter, optimizer-state, and metadata sizes. The logical storage for $N$ saved child states of comparable size is
\[
    S_N=N(S_{\mathrm{adapter}}+S_{\mathrm{opt}})+S_{\mathrm{meta}}.
\]
This total archive footprint grows linearly with the number of retained states.

\begin{table}[!htbp]
\centering
\small
\setlength{\tabcolsep}{4pt}
\caption{Checkpoint I/O for completed PAST--ProgressEMA trajectories on AC1 and Erd\H{o}s. Persistence and optimizer-shard loading are median [Q1, Q3] in seconds. Each task has 50 persistence samples; AC1 and Erd\H{o}s have 28 and 46 successful optimizer-loading samples, respectively. Aggregate share divides the sum of these measured intervals by total recorded execution time over 50 epochs.}
\label{tab:archive-overhead}
\begin{tabular}{lccc}
\toprule
Task & Persistence (s) & Opt. restore (s) & Aggregate share \\
\midrule
AC1 & $3.39\ [3.28,3.69]$ & $0.324\ [0.273,0.345]$ & $0.048\%$ \\
Erd\H{o}s & $3.28\ [3.04,3.69]$ & $0.302\ [0.254,0.359]$ & $0.062\%$ \\
\bottomrule
\end{tabular}
\end{table}

Checkpoint persistence measures writing the post-update adapter and optimizer state. The optimizer-restore column times optimizer-shard loading within trainer initialization. Each restore reads one selected state, while total stored checkpoint data grows with archive size.

\textcolor{blue}{Retrospectively, historical continuation revisits 8, 6, and 8 distinct non-root states on CP26, AC1, and Erd\H{o}s, respectively. Retaining these states and one current state would require at most approximately 22.83 GB of checkpoint storage, excluding the shared base model and root. This estimate describes hindsight storage, not an evaluated online eviction policy.}

\paragraph{\textcolor{blue}{Resource accounting for the extended runs.}}
Table~\ref{tab:matched-resource-accounting} reports resources for 47,616 candidates recorded in completed rounds, excluding inherited-batch costs; failed-attempt costs are not separately quantified (Appendix~\ref{sec:matched-rollout-comparison}). Training and restoration times include setup, reference scoring, updates and persistence on four Ascend 910B3 devices.

\begin{table}[H]
\centering
\small
\setlength{\tabcolsep}{4pt}
{\color{blue}
\caption{Recorded resources by completed-round rollout count. Tokens are in millions and training and restoration costs in NPU-hours.}
\label{tab:matched-resource-accounting}
\begin{tabular}{@{}llrrr@{}}
\toprule
Task (rollouts) & Method (updates) & Prompt & Completion & Train+Restore \\
\midrule
\multirow{3}{*}{CP26 (5,888)} & Current-only (92) & 11.50 & 61.68 & 33.19 \\
 & UG-TTT (92) & 12.54 & 47.70 & 50.05 \\
 & PAST (50) & 11.82 & 56.01 & 16.54 \\
\midrule
\multirow{3}{*}{AC1 (5,440)} & Current-only (85) & 22.88 & 46.44 & 26.19 \\
 & UG-TTT (85) & 20.15 & 35.79 & 45.84 \\
 & PAST (50) & 19.74 & 45.17 & 17.01 \\
\midrule
\multirow{3}{*}{Erd\H{o}s (4,544)} & Current-only (71) & 7.28 & 42.15 & 19.02 \\
 & UG-TTT (71) & 7.56 & 39.46 & 38.81 \\
 & PAST (50) & 7.81 & 40.04 & 15.09 \\
\bottomrule
\end{tabular}
}
\end{table}

\paragraph{ScorePUCT and Uniform controls.}
For the $k$th complete on-policy batch $D_k(v)$ observed for evaluated (active) node $v$, ScorePUCT takes the task-reward batch-best and averages across the node's observations:
\begin{equation}
    b_k(v)=\max_{x\in D_k(v)}r(x),
    \qquad
    Q(v)=\frac{1}{N(v)}\sum_{k=1}^{N(v)}b_k(v),
    \label{eq:score-puct-value}
\end{equation}
where $N(v)$ counts all complete on-policy direct or historical-resampling batches generated by $v$. Let $\mathcal{V}_t^{\mathrm{active}}$ denote the policies evaluated by selection time $t$. Define

\begin{align}
    N_t^{\Sigma}&=\sum_{w\in\mathcal{V}_t^{\mathrm{active}}}N(w),\\
    \Delta_{Q,t}&=\max\!\left\{\max_{w\in\mathcal{V}_t^{\mathrm{active}}}Q(w)-\min_{w\in\mathcal{V}_t^{\mathrm{active}}}Q(w),10^{-6}\right\},\\
    U_t(v)&=Q(v)+\frac{c_{\mathrm{puct}}\Delta_{Q,t}}{|\mathcal{V}_t^{\mathrm{active}}|}\frac{\sqrt{N_t^{\Sigma}}}{1+N(v)}.
    \label{eq:score-puct-score}
\end{align}
ScorePUCT selects
\begin{equation}
    \hat v_t=\arg\max_{v\in\mathcal{V}_t^{\mathrm{active}}}U_t(v),
    \qquad c_{\mathrm{puct}}=1.0.
\end{equation}
The uniform prior, $Q$-range floor, total-visit factor, and $(1+N(v))^{-1}$ decay match the selector used in the reported runs. Here $Q(v)$ is the mean performance across the node's observed batches, while ProgressEMA capability $s(v)$ is the largest observed batch-best reward. Uniform selects
\begin{equation}
    \hat v_t\sim\operatorname{Unif}(\mathcal{V}_t^{\mathrm{active}}).
    \label{eq:uniform-selector}
\end{equation}
Both controls select active nodes, and ScorePUCT ties follow the same fixed node ordering as ProgressEMA.

UG-TTT retains the same base model, task interface, solution-search protocol, primary 50-epoch horizon, and learning rate, and uses its ensemble-specific configuration: AdamW $(\beta_1,\beta_2)=(0.9,0.95)$, $\epsilon=10^{-8}$, weight decay 0, KL coefficient 0.01, predictive-MI exploration coefficient 0.1, nuclear-norm coefficient 0.075, and rank-16, alpha-32, dropout-0.05 LoRA adapters on the q/k/v/o attention projections. These UG-TTT comparison settings are used unchanged across tasks, without task-specific retuning.
Each of the eight solution-parent groups contributes eight rollouts. Within a group, the rollouts are assigned round-robin across the five ensemble members, with the three members receiving a second rollout rotating across epochs. Every trainable rollout is then scored under all five members, and the resulting loss-sample cohort is shared across the five member updates rather than being restricted to its generating member.

\Needspace{8\baselineskip}
\section{Case Studies: Reusing a Policy and Its Programs}
\label{sec:case-studies}

These cases trace the interaction between historical-policy continuation and reuse of archived programs within the shared Solution Archive, complementing the controlled comparison in Section~\ref{sec:controlled-continuation}.

\begin{figure}[H]
\centering
\includegraphics[width=0.94\linewidth]{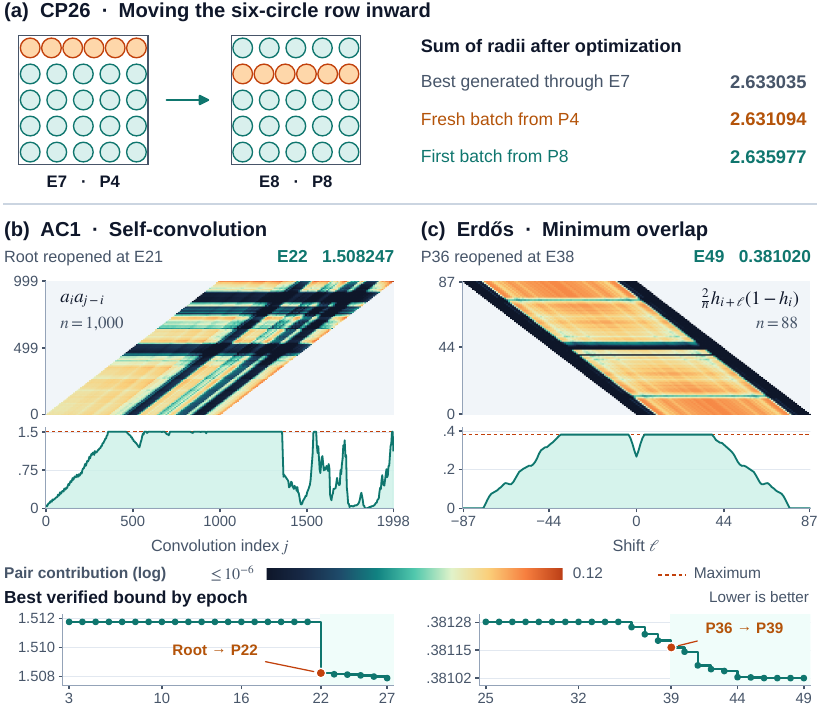}
\caption{\textbf{Three discoveries on reopened branches in CP26, AC1, and Erd\H{o}s.} \textbf{(a)} Circles show initial row counts, not the optimized packing. \textbf{(b, c)} At full resolution, summing the pair contributions in each column gives the convolution or correlation at that index. Its maximum is the verified objective. For AC1, we scale $a$ to sum to $\sqrt{2n}$; the heat map shows $10\times10$ block averages and the curve displays maxima over up to four consecutive indices. Orange dots mark the evaluations of $P_{22}$ and $P_{39}$.}
\label{fig:dual-reuse}
\end{figure}

Figure~\ref{fig:discovery-topology} traces the highlighted learning branches; Figure~\ref{fig:dual-reuse} gives the corresponding detailed discovery visualizations.

\paragraph{CP26: discovery along a reopened branch.}
At E7, $P_4$ is selected for historical continuation. Its fresh batch falls short of the best generated radius sum ($2.633035$); the program used in the highlighted child's prompt has a verified radius sum of $2.631094$. The program generated by $P_8$ changes the initial row counts from $(5,5,5,5,6)$ to $(5,5,5,6,5)$, the initial radius from $0.08$ to $0.09$, and the SLSQP iteration limit from $50{,}000$ to $100{,}000$. At E8, the best score in ProgressEMA's own batches rises to $2.635977$ (gain $0.002942$), and the best stored score rises from $2.634292$ to $2.635977$.

\paragraph{AC1: restarting from the root after a plateau.}
The best stored bound remains at $1.511776$ from E3 through E21. ProgressEMA then selects the root policy. The program supplied in the highlighted prompt starts from one sequence; the program generated by $P_{22}$ scores six diversified initial sequences and refines the best by linear programming. The self-convolution peak falls to $1.508247$.

\paragraph{Erd\H{o}s: extending a late branch.}
At E38, ProgressEMA reopens $P_{36}$, and its fresh batch lowers the best stored bound to $0.381195$. Its child $P_{39}$ reaches $0.381163$ at E39. Search continues along this branch to $P_{49}$, whose program combines differential evolution with constrained local refinement. Its 88-piece step function yields a maximum overlap of $0.381020$.

\end{document}